\PassOptionsToPackage{table}{xcolor}
\documentclass[11pt]{article}

\usepackage[final]{acl}
\usepackage{times}
\usepackage{latexsym}
\usepackage[T1]{fontenc}
\usepackage[utf8]{inputenc}
\usepackage{microtype}
\usepackage{inconsolata}

\usepackage{amsmath,amssymb}
\usepackage{graphicx}
\usepackage{booktabs}
\usepackage{multirow}
\usepackage{subcaption}
\usepackage[most]{tcolorbox}
\title{R$^2$-Transfer: Evidence-Grounded Verbal Reflection for Cross-City Few-Shot Forecasting}

\author{
  \textbf{Haichen Lyu\textsuperscript{1},}
  \textbf{Tong Li\textsuperscript{1}\thanks{Corresponding author.},}
  \textbf{Bo Liu\textsuperscript{1},}
  \textbf{Lik-Hang Lee\textsuperscript{2},} \\
  \textbf{Ning Yang\textsuperscript{3},}
  \textbf{Zhu Xiao\textsuperscript{1},}
  \textbf{Zhuo Tang\textsuperscript{1},}
  \textbf{Kenli Li\textsuperscript{1}} \\
  \textsuperscript{1}Hunan University,\\
  \textsuperscript{2}The Hong Kong Polytechnic University,\\
  \textsuperscript{3}Institute of Automation, Chinese Academy of Sciences \\
  \small{
   \textbf{Correspondence:} \href{tliay@hnu.edu.cn}{tliay@hnu.edu.cn}}
}

\begin{document}
\maketitle
\begin{abstract}
Cross-city few-shot forecasting transfers spatio-temporal knowledge to data-scarce cities, yet adaptation under limited target-city feedback faces attribution ambiguity and uncertain edit applicability. In this paper, we propose R$^2$-Transfer, an evidence-grounded verbal reflection framework that learns reliably from cross-city errors. Specifically, to resolve attribution ambiguity, R$^2$-Transfer retrieves aligned entries from a knowledge base and generates forecasts with explicit reasoning traces, grounding targeted updates in verifiable evidence. To address uncertain applicability, R$^2$-Transfer stores context-specific lessons as conditional verbal memories, refines prompts for recurring biases, and filters unstable edits via bounded checks and rollback. Evaluated on three cross-city benchmarks, R$^2$-Transfer outperforms state-of-the-art baselines on 15 of 18 few-shot evaluations. Further analyses confirm the necessity of reasoning traces, verbal guidance, and targeted multi-component reflection, while showing strong portability across diverse LLM backbones. Our source code is available at: \href{https://anonymous.4open.science/r/anonym261B}{https://anonymous.4open.science/r/anonym261B}
\end{abstract}

\section{Introduction}
Accurate spatio-temporal forecasting supports key urban tasks, including traffic control, bike-sharing dispatch, facility visit estimation~\citep{facilityvisit2023}, and anomaly analytics~\citep{urbananomaly2020,cityneuro2022}. Deep models achieve strong accuracy with abundant data~\citep{li2018diffusion,yu2018spatio,wu2019graph}, yet sensing costs and privacy limits leave many cities data-scarce. Cross-city few-shot forecasting offers a key solution by transferring patterns from a \mbox{data-rich} city to a \mbox{data-scarce} city. However, similar patterns across cities often evolve differently and bias transfer, making reflection on limited error feedback crucial before testing.
\begin{figure}[t]
    \centering
    \vspace{-2mm}
    \includegraphics[width=\linewidth]{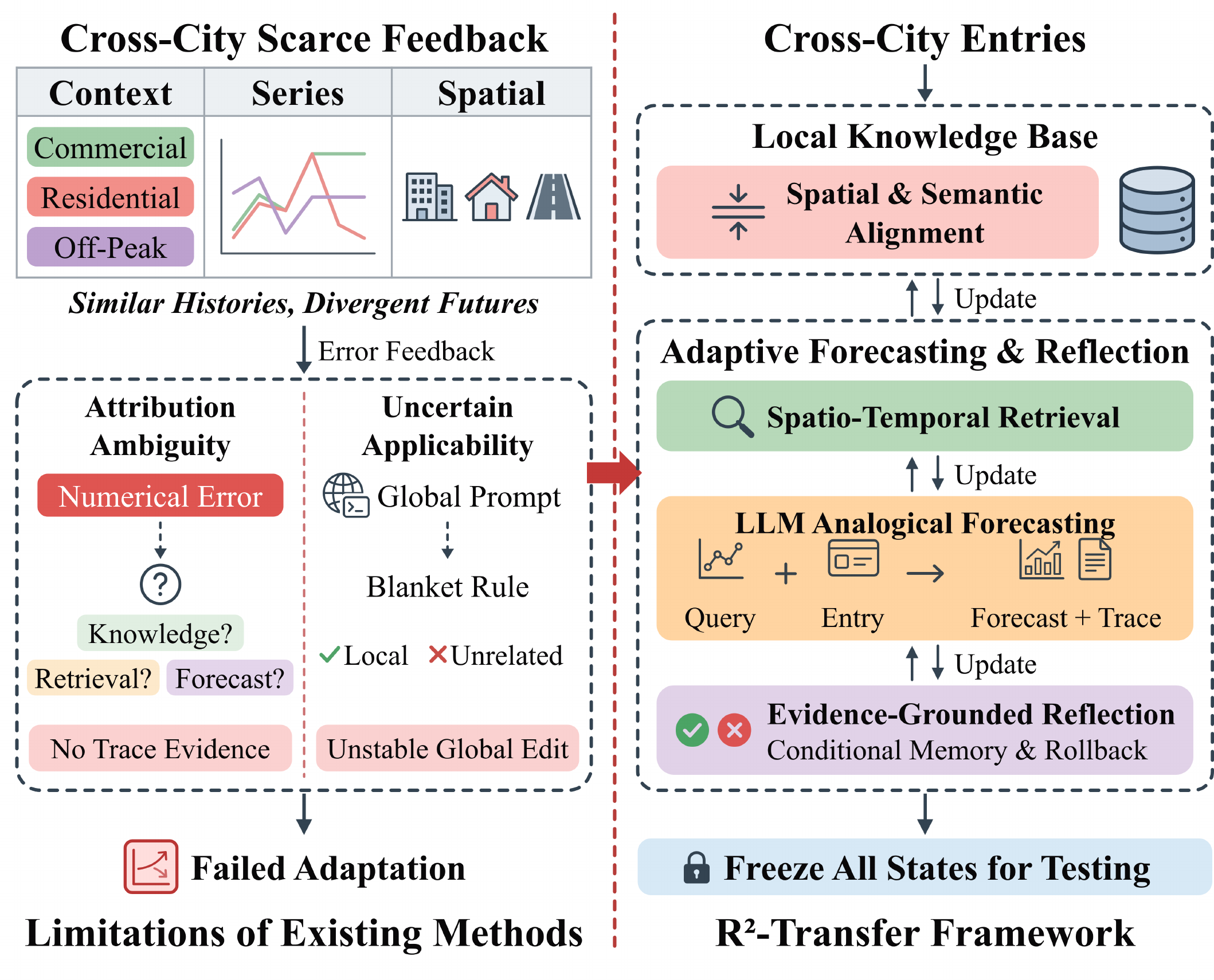}
    \vspace{-4.5mm}
    \caption{Existing methods face attribution ambiguity and unstable global edits under scarce cross-city feedback, while R$^2$-Transfer retrieves aligned cross-city entries and applies trace-grounded conditional reflection.}
    \label{fig:intro}
    \vspace{-3mm}
\end{figure}

Cross-city forecasting aims to predict future city dynamics in a target city using past patterns from a data-rich source city. Early methods share cross-city knowledge via region alignment, graph transfer, pattern banks, urban knowledge graphs, and conditional diffusion~\citep{lu2022spatiotemporal,jin2023transgtr,liu2023crosscity,yuan2024spatiotemporal,cellularkg2023,crossdiff2026}, while later studies adopt \mbox{large-scale} spatio-temporal pretraining for cross-city \mbox{generalization}~\citep{yuan2024unist,li2024urbangpt,Bigcity}. \mbox{Because} global weight compression blends \mbox{unrelated} source \mbox{patterns}, retrieval-augmented methods select matched past patterns for each \mbox{forecasting} task~\citep{han2025raft,ning2025tsrag}, and Large Language Models (LLMs) apply semantic reasoning to combine \mbox{retrieved} cases with target context~\citep{jiang2025stratats}. Most recently, studies have explored verbal reflection for iterative LLM \mbox{refinement}~\citep{madaan2023selfrefine,shinn2023reflexion} and \mbox{error-driven} prompt or memory updates for LLM \mbox{forecasting}~\citep{flairr}.

Despite these advances, existing methods face two core limitations when adapting to errors under limited target-city feedback. First, as illustrated in Fig.~\ref{fig:intro}, forecast failures suffer from ambiguity in attribution across knowledge coverage, selection, and utilization. A numerical error alone cannot reveal whether a relevant reference was unavailable, overlooked during retrieval, or misinterpreted during forecasting, and existing LLM reflection methods that inspect only final outputs still lack explicit intermediate evidence to separate these causes.  Second, corrections extracted from sparse failures face uncertainty in applicability. Different cities, urban zones, and time periods often share similar histories, yet diverge in future evolution, so a correction derived from one failure may aid similar contexts while degrading accuracy elsewhere. Under only a few days of adaptation data and zero test-time feedback, global edits from single failures easily destabilize unrelated tasks, as seen when a blanket rule following local declines fails during transient fluctuations. In contrast, natural language offers two complementary capabilities for cross-city reflection. Through verbal explanations, an LLM articulates how retrieved knowledge relates to local observations, providing verifiable evidence for failure diagnosis. Through natural-language rules, the model also specifies how to revise a forecasting decision and under what spatio-temporal conditions that revision applies.

To address these limitations, we propose \mbox{R$^2$-Transfer}, a verbal reflection framework for cross-city few-shot forecasting. R$^2$-Transfer uses natural language to expose how cross-city knowledge informs each forecast and to turn adaptation errors into context-conditioned reusable experience. Specifically, R$^2$-Transfer aligns source-city and target-adaptation observations into a compact knowledge base and retrieves one spatio-temporally matched entry that both guides forecasting and provides explicit evidence for error inspection. The LLM then combines this retrieved entry, target history, and stored verbal memories learned during adaptation to generate multi-step forecasts alongside an explicit reasoning trace recording retrieval relevance and how local observations balance against the retrieved reference. During adaptation, whenever an error exceeds a dynamic threshold, the reflection mechanism inspects the reasoning trace, retrieved evidence, and ground truth to select a single update target across knowledge admission, retrieval preference, or analogical reasoning, addressing the first limitation. To convert this diagnosis into reusable experience, \mbox{R$^2$-Transfer} encodes context-specific error patterns, corrective guidance, and applicability conditions into conditional verbal memories while refining prompt instructions for recurring biases. By verifying each candidate update through bounded checks and observation-window rollback over subsequent queries before freezing states for testing, R$^2$-Transfer prevents single-failure \mbox{overfitting} and preserves context-appropriate corrections, addressing the second limitation. 

In summary, the main contributions of this paper are as follows:

$\bullet$ \textbf{We propose R$^2$-Transfer}, a verbal reflection framework that pairs cross-city spatio-temporal retrieval with explicit language reasoning to learn from forecasting errors under limited target-city feedback. 

$\bullet$ \textbf{We design an evidence-grounded reflection mechanism} that uses explicit reasoning traces to select targeted updates, stores context-specific corrections as conditional verbal memories, and filters unstable edits via bounded checks and rollback.

$\bullet$ \textbf{\mbox{R$^2$-Transfer} achieves the lowest error in 15 of 18 few-shot evaluations.} Further analyses confirm that trace-grounded, multi-component reflection outperforms random updates, prompt-only refinement, and shuffled-trace reflection at long horizons while staying portable across LLMs.

\section{Preliminaries}
\subsection{Problem Definition}
Cross-city few-shot forecasting transfers spatio-temporal knowledge from a data-rich source city to predict future signals in a data-scarce target city. We represent a city by its spatial structure $\mathcal{S} = (\mathcal{V}, A)$, where $\mathcal{V}$ is a set of $N = |\mathcal{V}|$ observation nodes and $A \in \mathbb{R}^{N \times N}$ is their adjacency matrix. Each node records observations at a fixed sampling interval over $T$ time steps, forming a matrix $X \in \mathbb{R}^{T \times N}$ where $X_{t,v}$ denotes the value at node $v$ and step $t$. Given an input window of length $P$ and a forecasting horizon of length $Q$, each node-time pair $q = (v, t)$ defines a query with history $x_q = X_{t-P+1:t, v} \in \mathbb{R}^{P}$, future $y_q = X_{t+1:t+Q, v} \in \mathbb{R}^{Q}$, and local spatial context $\mathcal{S}_v$ induced by $A$ and available spatial attributes. We denote the source and target cities by superscripts $\mathrm{sr}$ and $\mathrm{tg}$. The source city provides a long observation span $\mathcal{D}^{\mathrm{sr}} = (X^{\mathrm{sr}}, \mathcal{S}^{\mathrm{sr}})$ with $X^{\mathrm{sr}} \in \mathbb{R}^{T^{\mathrm{sr}} \times N^{\mathrm{sr}}}$, whereas the target city offers only a brief adaptation span $\mathcal{D}_{\mathrm{ad}}^{\mathrm{tg}} = (X_{\mathrm{ad}}^{\mathrm{tg}}, \mathcal{S}^{\mathrm{tg}})$ with $X_{\mathrm{ad}}^{\mathrm{tg}} \in \mathbb{R}^{T_{\mathrm{ad}}^{\mathrm{tg}} \times N^{\mathrm{tg}}}$ and $T_{\mathrm{ad}}^{\mathrm{tg}} \ll T^{\mathrm{sr}}$. For each target query $q$, the node-level forecasting task estimates its $Q$-step future as
\begin{equation}
\hat{y}_q = \mathcal{F}\!\left(x_q, \mathcal{S}_v^{\mathrm{tg}};\, \mathcal{D}^{\mathrm{sr}}, \mathcal{D}_{\mathrm{ad}}^{\mathrm{tg}}\right),
\label{eq:task}
\end{equation}
where $\hat{y}_q \in \mathbb{R}^{Q}$ approximates the ground truth $y_q$.

\begin{figure}[t]
\vspace{-2mm}
\centering
\begin{minipage}[b]{0.48\columnwidth}
    \centering
    \includegraphics[width=\linewidth]{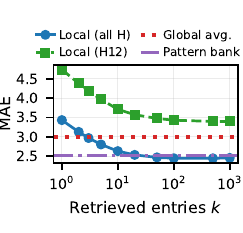}
    \vspace{-3mm}
    \phantomsubcaption
    \label{fig:sa}
\end{minipage}
\hfill
\begin{minipage}[b]{0.48\columnwidth}
    \centering
    \includegraphics[width=\linewidth]{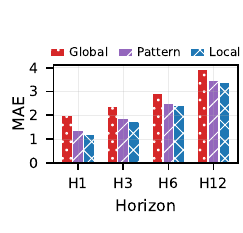}
    \phantomsubcaption
    \label{fig:sb}
\end{minipage}
\vspace{-3mm}
\caption{Model-free analogical study from the METR-LA to PEMS-BAY highway traffic datasets with $P = Q = 12$ and zero target training. Each strategy forecasts target queries directly by averaging the futures of retrieved source entries. (a) MAE across retrieved entries $k$. (b) Horizon-wise MAE of Global-Average, Pattern-Bank, and Local-Retrieval from H1 to H12.}
\label{fig:total}
\vspace{-3mm}
\end{figure}

\subsection{Global Transfer vs. Local Retrieval}
Evidence-grounded reflection requires explicit source-city entries that an LLM can inspect for each query. To test whether local retrieval outperforms global transfer, we conduct a model-free study on the METR-LA to PEMS-BAY highway traffic dataset pair. We segment the source city into entries with $P = Q = 12$ and forecast each target query by analogy without target-city training. We compare three strategies. Global-Average outputs the pool mean future, Pattern-Bank selects the nearest clustered prototype, and Local-Retrieval retrieves the $k$ source entries with the closest histories. As shown in Fig.~\ref{fig:total}, this study yields two observations. First, useful correspondence is local. In Fig.~\ref{fig:sa}, analogical Mean Absolute Error (MAE) follows a U-shaped curve across $k$, reaching its minimum with a small subset of nearest entries before rising toward Global-Average as $k$ approaches all entries. Second, local retrieval helps at every horizon. In Fig.~\ref{fig:sb}, Local-Retrieval lowers MAE relative to Global-Average and outperforms Pattern-Bank. However, history-only analogy still leaves an MAE of 3.40 at horizon H12 because this strategy ignores cross-city spatial context and cannot reflect on adaptation errors to accumulate reusable experience.

\label{sec:method}
\begin{figure*}[!t]
    \vspace{-2mm}
    \centering
    \includegraphics[width=0.98\textwidth]{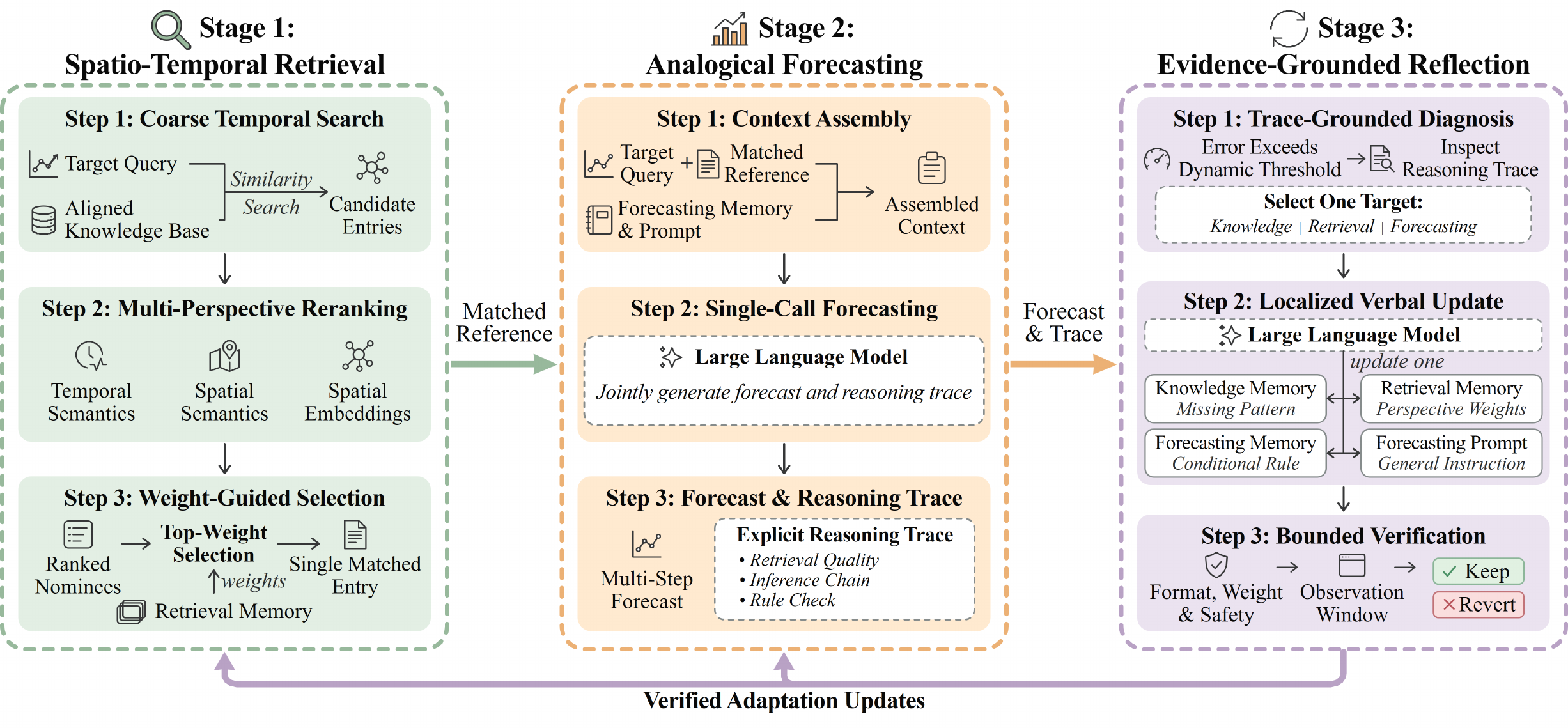}
    \vspace{-2mm}
    \caption{Framework overview of R$^2$-Transfer, which consists of three stages: spatio-temporal retrieval from an aligned knowledge base, single-call analogical forecasting with explicit reasoning traces, and evidence-grounded reflection that verifies localized memory and prompt updates during adaptation.}
    \label{fig:framework}
    \vspace{-3mm}
\end{figure*}

\section{Method}
\subsection{Framework Overview}
The framework of R$^2$-Transfer is illustrated in Fig.~\ref{fig:framework}. R$^2$-Transfer organizes cross-city few-shot forecasting around a bounded knowledge base $\mathcal{B}$ of aligned source-city and target-adaptation entries and an inspectable verbal reflection loop. First, \textbf{spatio-temporal retrieval} searches $\mathcal{B}$ in temporal and spatial perspectives to select a context-matched entry for each target query, providing both a forecast reference and an inspection path of evidence. Next, \textbf{analogical forecasting} prompts an LLM to integrate this retrieved entry, the target query, and learned verbal memories into a multi-step forecast accompanied by an explicit natural-language reasoning trace. During adaptation, \textbf{evidence-grounded reflection} monitors forecasting errors, inspects the reasoning trace to select one update target, and writes conditional verbal memories or prompt revisions verified by bounded checks and observation-window rollback before freezing all states for testing.

\subsection{Spatio-Temporal Retrieval}
\label{sec:retrieval}

Spatio-temporal retrieval selects one context-matched reference from $\mathcal{B}$ for each target query so trajectories from mismatched urban environments do not mislead downstream reasoning. Each entry in $\mathcal{B}$ pairs numerical observations with continuous embeddings and language-readable semantics as
\begin{equation}
    b_i = \{x_i, y_i, z_i^{\mathrm{tp}}, z_i^{\mathrm{sp}}, c_i^{\mathrm{tp}}, c_i^{\mathrm{sp}}\},
    \label{eq:entry}
\end{equation}
where $x_i$ and $y_i$ denote the history and future series, $z_i^{\mathrm{tp}}$ and $z_i^{\mathrm{sp}}$ denote temporal and target-aligned spatial embeddings, and $c_i^{\mathrm{tp}}$ and $c_i^{\mathrm{sp}}$ denote textual temporal and spatial semantics. Specifically, $c_i^{\mathrm{tp}}$ summarizes periodic phase and trend characteristics, while an LLM rewrites source-city Points of Interest (POIs) into a unified functional category vocabulary $c_i^{\mathrm{sp}}$ shared with the target city when POIs are available, leaving $c_i^{\mathrm{sp}}$ empty otherwise. To keep $\mathcal{B}$ compact, a bounded admission policy filters redundant entries by temporal-embedding similarity. A knowledge-base memory $\mathcal{M}_{\mathrm{KB}}$ records under-served query patterns identified by reflection so subsequent admission relaxes this redundancy filtering for matching target dynamics. Encoder, spatial alignment, and bounded maintenance rules are provided in Appendix~\ref{app:impl}.

Given an observed target query $b_q^{\mathrm{obs}} = \{x_q, z_q^{\mathrm{tp}}, z_q^{\mathrm{sp}}, c_q^{\mathrm{tp}}, c_q^{\mathrm{sp}}\}$, R$^2$-Transfer employs a coarse-to-fine retrieval pipeline. In the coarse stage, Approximate Nearest Neighbor (ANN) search over temporal embeddings filters $\mathcal{B}$ into a candidate set
\begin{equation}
    C_q = \mathrm{Top}_{b_i \in \mathcal{B}}\left(\cos(z_q^{\mathrm{tp}}, z_i^{\mathrm{tp}}), N_{\mathrm{ret}}\right),
    \label{eq:retrieval}
\end{equation}
where $N_{\mathrm{ret}}$ denotes the candidate-set size. Coarse temporal matching anchors candidates to compatible histories at low cost.

In the fine stage, R$^2$-Transfer independently reranks $C_q$ across three perspectives. \mbox{Textual} temporal semantics align periodic phase, unified spatial semantics match explicit urban functions when POIs are available, and aligned spatial embeddings capture implicit structural \mbox{proximity}. The two language-semantic perspectives rank \mbox{candidates} by matched contextual fields, whereas the spatial embedding perspective ranks candidates by cosine similarity. Independent reranking allows each perspective to nominate its top-ranked entry without conflating temporal and spatial evidence. R$^2$-Transfer then selects a single augmented entry $b_{\mathrm{aug}}$ nominated by the perspective with the highest discrete weight level in the retrieval memory $\mathcal{M}_{\mathrm{RT}}$, which reflection calibrates during adaptation from reasoning traces. This single-entry reference supplies a clean multi-step trajectory for downstream forecasting while preserving a direct evidence link that lets reflection distinguish retrieval mismatch from analogical forecasting bias.

\subsection{Analogical Forecasting}
\label{sec:forecasting}
Analogical forecasting integrates the retrieved cross-city reference $b_{\mathrm{aug}}$ with target-city dynamics to infer future trajectories alongside an explicit natural-language reasoning trace. To leverage experience learned during adaptation, this stage conditions the LLM on the forecasting memory $\mathcal{M}_{\mathrm{P}}$, which stores context-conditioned verbal lessons, and the forecasting prompt $\pi_{\mathrm{P}}$, which encodes general analogical instructions refined by reflection. Given $b_q^{\mathrm{obs}}$, $b_{\mathrm{aug}}$, $\mathcal{M}_{\mathrm{P}}$, and $\pi_{\mathrm{P}}$, the LLM jointly generates all $Q$ continuous forecast values and a structured reasoning trace in a single call as
\begin{equation}
    (\hat{y}_q, \psi_q) = f_{\mathrm{LLM}}(b_q^{\mathrm{obs}}, b_{\mathrm{aug}}, \mathcal{M}_{\mathrm{P}}; \pi_{\mathrm{P}}).
    \label{eq:forecast}
\end{equation}
Single-call generation prevents autoregressive error accumulation and uses the future trajectory of $b_{\mathrm{aug}}$ as a structural prior calibrated by local target dynamics and $\mathcal{M}_{\mathrm{P}}$. To support self-assessment of retrieval reliability, the prompt also supplies lightweight contextual metadata from the unselected perspective nominees. In $\psi_q$, the LLM explicitly evaluates retrieval quality against those nominees, documents the analogical inference chain behind $\hat{y}_q$, and checks whether the current spatio-temporal context triggers any applicability condition in $\mathcal{M}_{\mathrm{P}}$, as illustrated in Appendix~\ref{app:explainability}. These explicit verbal judgments expose how cross-city evidence shapes $\hat{y}_q$ and supply inspectable grounds for reflection during adaptation.

\subsection{Evidence-Grounded Reflection}
\label{sec:reflection}
\begin{figure}[tb]
    \vspace{-2mm}
    \centering
    \includegraphics[width=\linewidth]{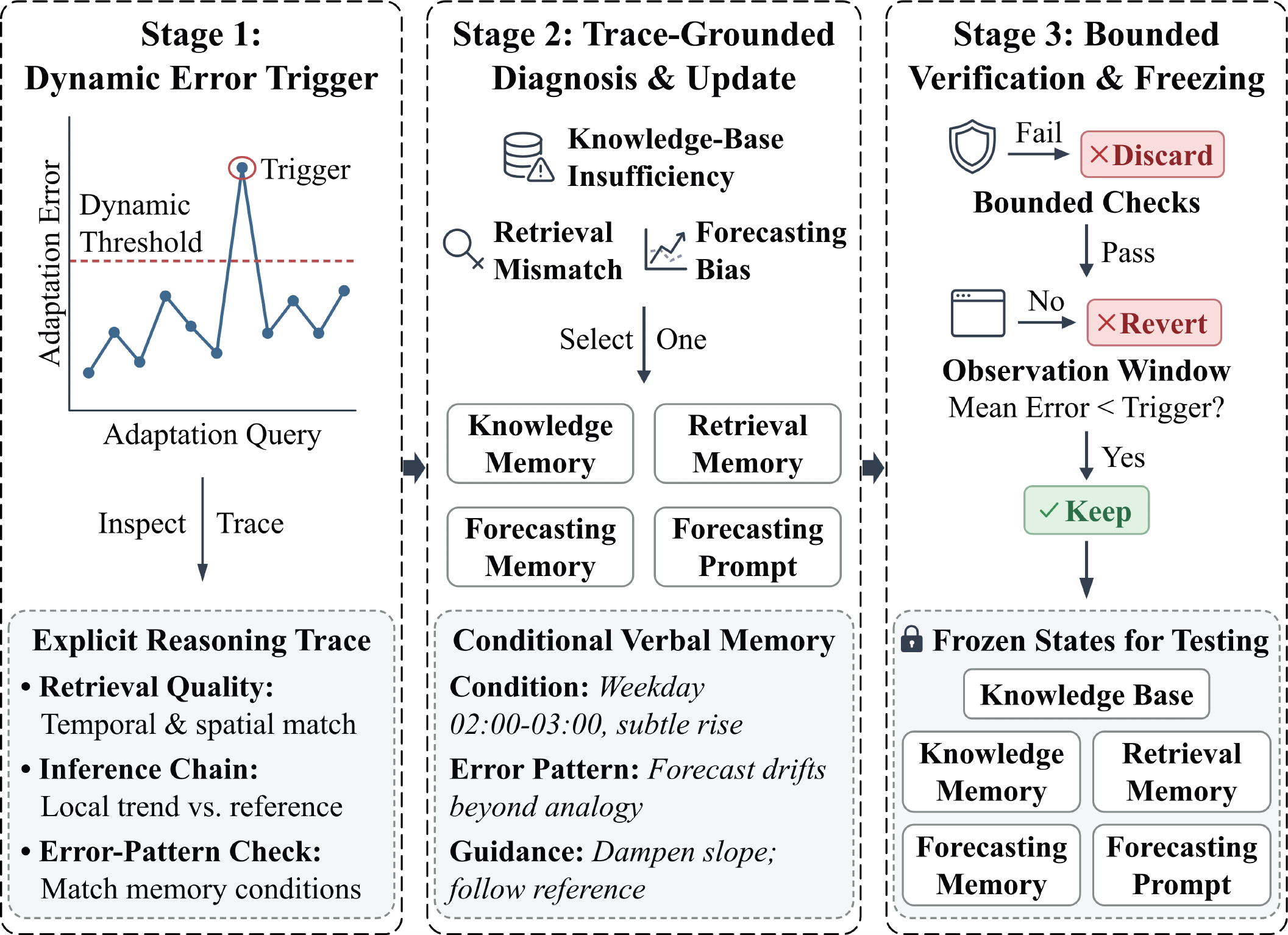}
    \vspace{-4.5mm}
    \caption{Workflow of evidence-grounded reflection. After an error trigger, reflection inspects the trace to update one state, verifies via bounded checks and an observation window, and freezes all states.}
    \label{fig:reflection}
    \vspace{-3mm}
\end{figure}
Across source warm-up and target adaptation, \mbox{R$^2$-Transfer} runs an evidence-grounded reflection loop to convert large forecasting errors into targeted memory and prompt updates. The reflection workflow is illustrated in Fig.~\ref{fig:reflection}. Once the $Q$-step ground truth $y_q$ of an adaptation query is observed, the framework computes its forecasting error $\epsilon_q$ and activates reflection when $\epsilon_q$ exceeds a dynamic threshold over the Exponential Moving Average (EMA) of recent adaptation errors as
\begin{equation}
    \mathbb{I}_{\mathrm{reflect}}(q) = \mathbb{I}\left[\epsilon_q > (1 + \gamma)\bar{\epsilon}\right],
    \label{eq:trigger}
\end{equation}
where $\bar{\epsilon}$ denotes the EMA of recent adaptation errors and $\gamma > 0$ is a relative threshold factor. This relative threshold focuses reflection on abrupt forecasting errors during adaptation. Once triggered, an LLM inspects the query, the retrieved entry $b_{\mathrm{aug}}$, the forecast $\hat{y}_q$, the observed ground truth $y_q$, and the reasoning trace $\psi_q$ to diagnose the failure cause and propose one candidate state update.

\subsubsection{Trace-Grounded Diagnosis}
Trace-grounded diagnosis isolates the cause of a forecasting failure from the explicit reasoning trace $\psi_q$ and restricts each reflection step to one responsible component. Single-component targeting prevents confounded multi-state edits and allows the subsequent observation window to verify each revision independently. By inspecting cited reference fields and intermediate judgments in $\psi_q$, the LLM attributes the failure to one of three causes. The LLM diagnoses knowledge-base insufficiency when $\psi_q$ repeatedly judges the cited reference fields uninformative across recent queries. Reflection diagnoses retrieval mismatch when $\psi_q$ indicates that the selected perspective yielded a poor contextual match while another nominated perspective better aligns with the query. Otherwise, when $b_{\mathrm{aug}}$ matches the query coherently yet $\hat{y}_q$ drifts beyond what the analogy supports, reflection attributes the error to forecasting bias.

\subsubsection{Localized State Updates}
Localized state updates translate the diagnosed cause into one focused revision across four states. For knowledge-base insufficiency, \mbox{R$^2$-Transfer} records the under-served query pattern in $\mathcal{M}_{\mathrm{KB}}$ so subsequent admission relaxes redundancy filtering for matching target entries. For retrieval mismatch, R$^2$-Transfer shifts discrete perspective weights in $\mathcal{M}_{\mathrm{RT}}$ by downgrading the perspective that nominated $b_{\mathrm{aug}}$ and upgrading the perspective supported by $\psi_q$. For analogical forecasting bias, R$^2$-Transfer separates context-specific corrections from general reasoning flaws. When an error depends on specific spatio-temporal conditions, R$^2$-Transfer writes a conditional verbal memory in $\mathcal{M}_{\mathrm{P}}$ that binds explicit natural-language applicability conditions, such as day type, time window, and local trend, to the observed error pattern and corrective guidance. When the diagnosed bias reflects a recurring flaw in the combination of retrieved references with local observations, the framework revises a concise instruction in $\pi_{\mathrm{P}}$.

\begin{table*}[tb]
\vspace{-3mm}
\centering
\footnotesize
\setlength{\tabcolsep}{1.2pt}
\renewcommand{\arraystretch}{0.90}
\newcommand{\result}[2]{\shortstack{#1\\[-1pt]{\scriptsize $\pm$#2}}}
\caption{Performance comparison on METR-LA $\rightarrow$ PEMS-BAY (M-P), Didi-Shenzhen $\rightarrow$ Didi-Chengdu (S-C), and NY Bike $\rightarrow$ DC Bike (N-D). Cells report mean above standard deviation, with best means in \textbf{bold} and second-best \underline{underlined}. Improve shows relative error reduction over the best baseline.}
\label{tab:overall_comparison}
\vspace{-3mm}
\resizebox{\textwidth}{!}{%
\begin{tabular}{l *{18}{c}}
\toprule
\multirow{3}{*}{\textbf{Method}}
& \multicolumn{6}{c}{\textbf{M-P}}
& \multicolumn{6}{c}{\textbf{S-C}}
& \multicolumn{6}{c}{\textbf{N-D}} \\
\cmidrule(lr){2-7} \cmidrule(lr){8-13} \cmidrule(lr){14-19}
& \multicolumn{2}{c}{\textbf{5 min}}
& \multicolumn{2}{c}{\textbf{15 min}}
& \multicolumn{2}{c}{\textbf{60 min}}
& \multicolumn{2}{c}{\textbf{10 min}}
& \multicolumn{2}{c}{\textbf{30 min}}
& \multicolumn{2}{c}{\textbf{120 min}}
& \multicolumn{2}{c}{\textbf{1 hour}}
& \multicolumn{2}{c}{\textbf{3 hours}}
& \multicolumn{2}{c}{\textbf{12 hours}} \\
\cmidrule(lr){2-3} \cmidrule(lr){4-5} \cmidrule(lr){6-7}
\cmidrule(lr){8-9} \cmidrule(lr){10-11} \cmidrule(lr){12-13}
\cmidrule(lr){14-15} \cmidrule(lr){16-17} \cmidrule(lr){18-19}
& MAE & RMSE & MAE & RMSE & MAE & RMSE
& MAE & RMSE & MAE & RMSE & MAE & RMSE
& MAE & RMSE & MAE & RMSE & MAE & RMSE \\
\midrule
TransGTR
& \result{1.12}{0.03} & \result{2.14}{0.08} & \result{1.78}{0.10} & \result{3.38}{0.14} & \result{3.26}{0.17} & \result{5.64}{0.30}
& \result{2.26}{0.10} & \result{3.21}{0.36} & \result{2.72}{0.15} & \result{4.17}{0.21} & \result{3.73}{0.23} & \result{5.65}{0.31}
& \result{1.18}{0.17} & \result{2.47}{0.09} & \result{1.65}{0.10} & \result{\textbf{2.93}}{0.13} & \result{1.98}{0.11} & \result{3.64}{0.08} \\
TPB
& \result{1.09}{0.06} & \result{1.91}{0.09} & \result{1.60}{0.14} & \result{3.16}{0.15} & \result{3.28}{0.22} & \result{5.47}{0.19}
& \result{2.13}{0.09} & \result{3.08}{0.11} & \result{2.67}{0.08} & \result{3.84}{0.10} & \result{3.49}{0.10} & \result{5.04}{0.08}
& \result{1.23}{0.07} & \result{2.45}{0.06} & \result{1.60}{0.07} & \result{3.11}{0.09} & \result{2.00}{0.12} & \result{3.82}{0.10} \\
GPD
& \result{\underline{1.07}}{0.05} & \result{1.96}{0.04} & \result{1.56}{0.08} & \result{3.23}{0.10} & \result{3.12}{0.12} & \result{5.39}{0.23}
& \result{2.18}{0.05} & \result{3.12}{0.03} & \result{2.54}{0.04} & \result{3.76}{0.07} & \result{3.51}{0.08} & \result{\underline{4.77}}{0.15}
& \result{\underline{1.13}}{0.04} & \result{2.40}{0.05} & \result{\underline{1.53}}{0.05} & \result{3.00}{0.09} & \result{1.98}{0.14} & \result{4.06}{0.11} \\
UniST
& \result{1.98}{0.04} & \result{3.49}{0.09} & \result{2.22}{0.07} & \result{4.74}{0.13} & \result{4.07}{0.14} & \result{7.56}{0.21}
& \result{2.30}{0.10} & \result{3.17}{0.09} & \result{2.72}{0.13} & \result{4.00}{0.17} & \result{4.06}{0.15} & \result{5.69}{0.19}
& \result{1.35}{0.07} & \result{2.83}{0.10} & \result{1.92}{0.11} & \result{3.86}{0.13} & \result{2.27}{0.14} & \result{4.52}{0.11} \\
BIGCity
& \result{1.56}{0.05} & \result{2.58}{0.06} & \result{1.97}{0.09} & \result{3.47}{0.17} & \result{3.39}{0.22} & \result{5.73}{0.26}
& \result{2.20}{0.07} & \result{3.08}{0.07} & \result{2.68}{0.08} & \result{3.93}{0.08} & \result{3.77}{0.10} & \result{5.26}{0.15}
& \result{1.38}{0.05} & \result{2.96}{0.05} & \result{1.85}{0.08} & \result{3.70}{0.12} & \result{2.18}{0.1} & \result{4.65}{0.12} \\
UrbanGPT
& \result{1.10}{0.03} & \result{\underline{1.88}}{0.09} & \result{1.52}{0.07} & \result{\underline{3.01}}{0.14} & \result{2.99}{0.18} & \result{5.29}{0.20}
& \result{2.18}{0.11} & \result{3.32}{0.11} & \result{2.51}{0.13} & \result{3.69}{0.10} & \result{3.36}{0.15} & \result{4.88}{0.20}
& \result{1.14}{0.04} & \result{2.35}{0.08} & \result{1.65}{0.08} & \result{3.20}{0.10} & \result{1.93}{0.13} & \result{3.81}{0.14} \\
XRAG4TS
& \result{\textbf{1.03}}{0.07} & \result{\underline{1.88}}{0.06} & \result{\underline{1.49}}{0.09} & \result{3.02}{0.15} & \result{\underline{2.92}}{0.14} & \result{\underline{5.00}}{0.21}
& \result{\textbf{1.90}}{0.05} & \result{\underline{3.01}}{0.05} & \result{\underline{2.43}}{0.08} & \result{\underline{3.67}}{0.09} & \result{\underline{3.25}}{0.15} & \result{4.90}{0.23}
& \result{1.14}{0.07} & \result{\underline{2.33}}{0.14} & \result{\underline{1.53}}{0.10} & \result{3.04}{0.14} & \result{\underline{1.90}}{0.15} & \result{\underline{3.62}}{0.18} \\
\midrule
\textbf{R$^2$-Transfer}
& \result{\underline{1.07}}{0.06} & \result{\textbf{1.82}}{0.10} & \result{\textbf{1.34}}{0.10} & \result{\textbf{2.53}}{0.13} & \result{\textbf{2.41}}{0.18} & \result{\textbf{4.15}}{0.27}
& \result{\underline{2.06}}{0.11} & \result{\textbf{2.96}}{0.09} & \result{\textbf{2.39}}{0.15} & \result{\textbf{3.42}}{0.11} & \result{\textbf{2.94}}{0.21} & \result{\textbf{4.28}}{0.26}
& \result{\textbf{1.10}}{0.05} & \result{\textbf{2.26}}{0.07} & \result{\textbf{1.52}}{0.06} & \result{\underline{2.97}}{0.11} & \result{\textbf{1.81}}{0.14} & \result{\textbf{3.53}}{0.18} \\
\midrule
\rowcolor{gray!15}
\textbf{Improve}
& -- & +3.19\% & +10.07\% & +15.95\% & +17.47\% & +17.00\%
& -- & +1.66\% & +1.65\% & +6.81\% & +9.54\% & +10.27\%
& +2.65\% & +3.00\% & +0.65\% & -- & +4.74\% & +2.49\% \\
\bottomrule
\end{tabular}
}
\vspace{-3mm}
\end{table*}

\subsubsection{Bounded Verification}
Bounded verification safeguards adaptation stability under limited target data via pre-application constraints and post-application generalization checks. Before any candidate update takes effect, R$^2$-Transfer enforces three bounded checks covering output format validity, step-size bounds on weight shifts in $\mathcal{M}_{\mathrm{RT}}$, and prompt safety rules on $\pi_{\mathrm{P}}$, discarding invalid or abrupt edits. Each applied update then enters an observation window of $W$ subsequent adaptation queries. If the mean forecasting error across this window does not fall below the triggering error, R$^2$-Transfer reverts the update and restores the prior state. This check acts as an adaptation safeguard against destabilizing edits, while overall generalization is evaluated after freezing $\mathcal{B}$, $\mathcal{M}_{\mathrm{KB}}$, $\mathcal{M}_{\mathrm{RT}}$, $\mathcal{M}_{\mathrm{P}}$, and $\pi_{\mathrm{P}}$ for testing.

\section{Experiment}
In this section, we conduct experiments on three real-world cross-city benchmarks to evaluate the forecasting accuracy, reflection behavior, and computational efficiency of R$^2$-Transfer.

\subsection{Experimental Setup}
\subsubsection{Datasets}
We evaluate R$^2$-Transfer on two tasks across three source-to-target city pairs, covering traffic speed forecasting and bike-demand forecasting. For traffic speed forecasting without POIs, METR-LA and PEMS-BAY record 5-minute highway traffic speeds, forming the \mbox{METR-LA} to PEMS-BAY (M-P) transfer pair. Similarly, \mbox{Didi-Shenzhen} and Didi-Chengdu record 10-minute urban traffic speeds, forming the Didi-Shenzhen to Didi-Chengdu (S-C) transfer pair. For bike-demand forecasting with POIs, NY Bike and DC Bike record hourly bike-sharing demand with urban POI annotations, forming the NY Bike to DC Bike \mbox{(N-D)} transfer pair. For each source city, the first 90\% of the timeline initializes the knowledge base, and the remaining 10\% serves as warm-up adaptation data. To simulate few-shot transfer, each target city provides only its first three training days for adaptation, while the disjoint final 10\% forms the test set. Knowledge base entries and test queries use non-overlapping windows with a 12-step history and a 12-step future. Dataset statistics and splits are provided in Appendix~\ref{app:datasets}.

\subsubsection{Baselines, Metrics, and Settings}
We compare R$^2$-Transfer with 13 baselines under identical source and target data budgets. Table~\ref{tab:overall_comparison} presents the seven cross-city, foundation, and LLM baselines, including TransGTR~\citep{jin2023transgtr}, TPB~\citep{liu2023crosscity}, GPD~\citep{yuan2024spatiotemporal}, UniST~\citep{yuan2024unist}, BIGCity~\citep{Bigcity}, UrbanGPT~\citep{li2024urbangpt}, and XRAG4TS~\citep{jiang2025stratats}, while six statistical and single-city baselines appear in Appendix~\ref{app:full_comparison}. By default, R$^2$-Transfer uses GPT-o1 without fine-tuning and freezes all states before testing. We report MAE and Root Mean Squared Error (RMSE) over five runs, with baseline descriptions and settings in Appendices~\ref{app:baselines} and~\ref{app:impl}.

\subsection{Experimental Results}
\subsubsection{Overall Comparison}
\begin{table*}[t]
\addtocounter{table}{1}
\vspace{-2mm}
\centering
\caption{Comparison of reflection strategies on M-P and N-D under the identical adaptation budget. Trigger, Applied, and Keep report reflection activation, bounded-check pass, and retention rates during adaptation. MAE@12 and RMSE@12 report 60-minute test errors on M-P and 12-hour test errors on N-D, with best results in \textbf{bold}.}
\label{tab:reflection_comp}
\vspace{-2mm}
\resizebox{\textwidth}{!}{%
\begin{tabular}{l ccccc ccccc}
\toprule
\multirow{2}{*}{\textbf{Reflection Strategy}} & \multicolumn{5}{c}{\textbf{M-P}} & \multicolumn{5}{c}{\textbf{N-D}} \\
\cmidrule(lr){2-6} \cmidrule(lr){7-11}
& Trigger & Applied & Keep & MAE@12 & RMSE@12 & Trigger & Applied & Keep & MAE@12 & RMSE@12 \\
\midrule
Random Reflection & 11.17\% & 66.35\% & 75.08\% & 4.33 & 8.40 & 12.30\% & 72.44\% & 71.24\% & 3.03 & 6.45 \\
FLAIRR-TS Refinement & 17.59\% & 90.70\% & 83.91\% & 3.01 & 5.09 & 16.83\% & 89.12\% & 88.62\% & 2.06 & 3.81 \\
Shuffled Reasoning Trace & 13.92\% & 80.32\% & 78.83\% & 3.29 & 5.47 & 15.42\% & 81.02\% & 75.31\% & 2.10 & 4.08 \\
\midrule
\rowcolor{gray!15}
\textbf{R$^2$-Transfer} & 14.91\% & 97.04\% & 81.04\% & \textbf{2.41} & \textbf{4.15} & 10.51\% & 90.74\% & 85.81\% & \textbf{1.81} & \textbf{3.53} \\
\bottomrule
\end{tabular}%
}
\vspace{-3mm}
\addtocounter{table}{-2}
\end{table*}
Table~\ref{tab:overall_comparison} reports the overall few-shot results across M-P, S-C, and N-D. \mbox{R$^2$-Transfer} achieves the best results on 15 of the 18 evaluations. Compared with TPB and GPD, \mbox{R$^2$-Transfer} reduces the long-term MAE and RMSE on M-P and S-C. These gains stem from retrieving query-matched source entries, whereas TPB compresses knowledge into a pattern bank and GPD transfers knowledge through global model parameters. Compared with the strongest zero-shot generalist baseline UrbanGPT, R$^2$-Transfer lowers 60-minute MAE and RMSE on M-P by 19.40\% and 21.55\%, because retrieved entries provide explicit multi-step reference time series beyond globally parameterized weights. Besides, two-sided paired $t$-tests with Holm correction on M-P confirm statistically significant gains over the strongest baseline XRAG4TS at 15 and 60 minutes (Appendix~\ref{app:significance}). By combining cross-city spatial alignment, multi-perspective retrieval, and evidence-grounded reflection, \mbox{R$^2$-Transfer} supplies more contextually aligned local references than temporal-only retrieval under static prompts. Under zero-shot transfer without target-city adaptation data, R$^2$-Transfer wins 11 of 12 evaluations against UniST, BIGCity, and UrbanGPT on M-P and N-D (Appendix~\ref{app:zeroshot}).
\begin{table}[t]
\vspace{-2mm}
\centering
\caption{Ablation results on M-P and N-D. Steps 1/3/12 denote 5/15/60 min on M-P and 1/3/12 h on N-D. Cells report MAE/RMSE, with best results in \textbf{bold}.}
\label{tab:ablation_full}
\vspace{-2mm}
\resizebox{\columnwidth}{!}{%
\begin{tabular}{l ccc ccc}
\toprule
\multirow{2}{*}{\textbf{Variant}} & \multicolumn{3}{c}{\textbf{M-P}} & \multicolumn{3}{c}{\textbf{N-D}} \\
\cmidrule(lr){2-4} \cmidrule(lr){5-7}
& Step 1 & Step 3 & Step 12 & Step 1 & Step 3 & Step 12 \\
\midrule
w/o RAG & \textbf{1.07}/1.88 & 1.56/3.30 & 3.17/5.24 & 1.15/2.37 & 1.58/3.14 & 1.99/3.85 \\
w/o Sem. Rerank & 1.08/1.84 & 1.36/2.85 & 2.47/4.44 & 1.13/2.32 & 1.60/3.15 & 1.93/3.94 \\
w/o Spatial Align & 1.10/1.95 & 1.54/3.16 & 3.09/5.13 & 1.18/2.29 & 1.58/3.08 & 1.97/3.88 \\
w/o Reflection & \textbf{1.07}/1.88 & 1.41/2.93 & 3.04/5.25 & \textbf{1.10}/2.35 & 1.61/3.17 & 2.00/3.83 \\
\midrule
w/o Verbal Guidance & 1.10/1.90 & 1.65/3.39 & 3.35/5.34 & 1.20/2.47 & 1.60/3.09 & 1.94/4.00 \\
w/o Reasoning Trace & 1.12/1.86 & 1.60/3.31 & 3.19/5.10 & 1.24/2.36 & 1.62/3.15 & 1.98/3.97 \\
\midrule
\rowcolor{gray!15}
\textbf{R$^2$-Transfer} & \textbf{1.07}/\textbf{1.82} & \textbf{1.34}/\textbf{2.53} & \textbf{2.41}/\textbf{4.15} & \textbf{1.10}/\textbf{2.26} & \textbf{1.52}/\textbf{2.97} & \textbf{1.81}/\textbf{3.53} \\
\bottomrule
\end{tabular}%
}
\vspace{-3mm}
\addtocounter{table}{1}
\end{table}

\subsubsection{Ablation Study}
\label{sec:Ablation}
To quantify the contribution of each component in R$^2$-Transfer, we compare the full framework against four component-removal variants, disabling retrieval in w/o RAG, semantic reranking in w/o Sem. Rerank, spatial projection in w/o Spatial Align, and adaptation reflection in w/o Reflection. As shown in Table~\ref{tab:ablation_full}, every removal degrades overall accuracy across both benchmarks, with w/o RAG causing the largest drop on M-P and w/o Sem. Rerank and w/o Reflection causing the sharpest 12-hour RMSE and MAE drops on N-D with POIs. Furthermore, we evaluate two language-mechanism ablations by removing context-conditioned verbal rules in w/o Verbal Guidance and omitting explicit reasoning traces in w/o Reasoning Trace. Both variants trail \mbox{R$^2$-Transfer} at every horizon and degrade accuracy more sharply than w/o Reflection on most metrics. Specifically, w/o Verbal Guidance incurs the largest 15- and 60-minute errors on M-P and the highest 12-hour RMSE on N-D at 4.00, while w/o Reasoning Trace incurs the worst short-horizon MAE on both benchmarks. When reflection runs without verifiable reasoning traces, diagnosis relies on numerical errors alone and triggers misattributed updates. Similarly, when reflection updates states without context-conditioned verbal rules, unconditioned edits destabilize unrelated queries and degrade accuracy below w/o Reflection. Supporting analyses further confirm the benefits of the 14-category POI taxonomy (Appendix~\ref{app:poi}), cross-city knowledge-base alignment across temporal regimes (Appendix~\ref{app:kb_analysis}), and the default $N_{\mathrm{ret}} = 3$ and $|\mathcal{B}|_{\max} = 50\text{K}$ settings (Appendix~\ref{app:hyperparam}).

\subsubsection{Reflection Analysis}
\label{sec:reflection_analysis}
\begin{figure}[t]
\vspace{-2mm}
\centering
\begin{subfigure}[b]{0.56\columnwidth}
    \centering
    \includegraphics[width=\linewidth]{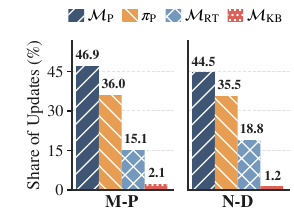}
    \vspace{-5mm}
    \caption{}
    \label{fig:refl_a}
\end{subfigure}
\hfill
\begin{subfigure}[b]{0.42\columnwidth}
    \centering
    \includegraphics[width=\linewidth]{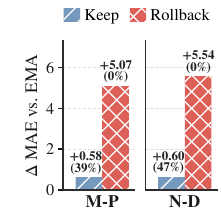}
    \vspace{-5mm}
    \caption{}
    \label{fig:refl_b}
\end{subfigure}
\vspace{-5mm}
\caption{Reflection behavior on M-P and N-D. (a) Update share across states. (b) Window MAE shift vs.\ EMA (pre-reversion for Rollback; win rates shown).}
\label{fig:reflection_analysis}
\vspace{-4.5mm}
\end{figure}
We compare R$^2$-Transfer against three controlled reflection strategies under the identical adaptation budget in Table~\ref{tab:reflection_comp} to examine why targeted, multi-component, trace-grounded reflection is necessary. First, Random Reflection retains the trigger and original trace but edits a random component. This strategy yields the lowest bounded-check pass rates, the lowest retention rates, and the highest test errors, exceeding even w/o Reflection. Arbitrary edits destabilize adaptation and confirm that reflection must target the responsible error source. Second, FLAIRR-TS~\citep{flairr} Refinement restricts updates to iterative prompt refinement while keeping our trigger, checks, and rollback. Despite achieving the highest retention rates, FLAIRR-TS triggers reflection most frequently and trails R$^2$-Transfer. Prompt-only edits cannot resolve knowledge-base gaps or retrieval mismatches, confirming the need for coordinated updates across $\mathcal{M}_{\mathrm{KB}}$, $\mathcal{M}_{\mathrm{RT}}$, $\mathcal{M}_{\mathrm{P}}$, and $\pi_{\mathrm{P}}$. Third, Shuffled Reasoning Trace replaces the current trace with one from another query while preserving the retrieved entry and observed error. Although partial cues from the error and retrieved case lower MAE@12 over Random Reflection, Shuffled Reasoning still trails R$^2$-Transfer. Semantic correspondence between the reasoning trace and current failure is therefore essential for accurate diagnosis.
Fig.~\ref{fig:refl_a} further breaks down applied updates across the four states. Conditional verbal memories $\mathcal{M}_{\mathrm{P}}$ receive the largest share on M-P and N-D, followed by prompt revisions $\pi_{\mathrm{P}}$. Over 64\% of applied updates target non-prompt states, explaining why prompt-only refinement trails coordinated reflection, while the small $\mathcal{M}_{\mathrm{KB}}$ share confirms strong initial coverage from bounded admission. Fig.~\ref{fig:refl_b} shows that retained updates stay within 0.60 MAE of the pre-update EMA baseline while rolled-back updates exceed it by over 5.0 before reversion, confirming reliable filtering of destabilizing edits. Qualitative inspections further illustrate retrieval disambiguation (Appendix~\ref{app:case_study}) and auditable reasoning traces (Appendix~\ref{app:explainability}).

\subsubsection{Backbone Portability and Efficiency}
\label{app:efficiency}
\begin{table}[t]
\vspace{-2mm}
\centering
\caption{Accuracy and efficiency across eight LLM backbones on M-P. Best accuracy is in \textbf{bold}, the shaded row marks the top model. Local indicates local deployment with no API charge.}
\label{tab:efficiency}
\vspace{-2mm}
\resizebox{\columnwidth}{!}{%
\begin{tabular}{l ccc cc}
\toprule
\textbf{Backbone} & \textbf{5 min} & \textbf{15 min} & \textbf{60 min} & \textbf{Latency (s)} & \textbf{Cost/1K (\$)} \\
\midrule
Llama-2-7B & 1.11/2.09 & 1.63/3.30 & 3.42/4.45 & -- & Local \\
Qwen3-8B & 1.23/2.05 & 1.62/2.95 & 3.40/4.73 & -- & Local \\
Qwen3-32B & 1.08/1.82 & 1.50/2.73 & 2.81/4.41 & -- & 0.11 \\
\midrule
Gemini 2.0 Flash Exp. & 1.15/2.03 & 1.52/3.11 & 3.23/5.37 & 28.1 & 1.47 \\
DeepSeek-R1 & 1.09/1.88 & 1.40/2.64 & 2.57/4.36 & 48.8 & 3.39 \\
Claude Sonnet 4 & 1.07/\textbf{1.80} & 1.37/2.62 & 2.43/4.20 & 43.7 & 21.15 \\
GPT-o1 & 1.07/1.82 & 1.34/2.53 & 2.41/4.15 & 30.2 & 92.75 \\
\midrule
\rowcolor{gray!15}
\textbf{GPT-5} & \textbf{1.03}/\textbf{1.80} & \textbf{1.29}/\textbf{2.48} & \textbf{2.37}/\textbf{4.11} & 22.7 & 15.74 \\
\bottomrule
\end{tabular}%
}
\vspace{-3mm}
\end{table}

To evaluate backbone portability and the accuracy-cost trade-off, we test R$^2$-Transfer across four proprietary and four open-weight frozen LLMs on M-P. As shown in Table~\ref{tab:efficiency}, R$^2$-Transfer operates reliably across all backbones and scales with reasoning capacity. GPT-5 achieves the lowest error across every horizon, lowering per-query latency from 30.2 s to 22.7 s and cost per 1,000 queries from \$92.75 to \$15.74 relative to GPT-o1. DeepSeek-R1 reduces API cost further to \$3.39, and Qwen3-32B cuts API cost by 96.8\% relative to DeepSeek-R1 to \$0.11. By contrast, 7B and 8B models raise 60-minute MAE to 3.42 and 3.40 because small backbones struggle to reconcile retrieved time series, spatial context, and memories at long horizons.

Because R$^2$-Transfer freezes all states before testing and disables reflection during inference, each test query requires only one LLM call with zero reflection overhead. Conventional graph baselines infer in milliseconds at negligible cost, whereas R$^2$-Transfer targets high long-horizon accuracy with inspectable reasoning traces. Across all 325 sensors in PEMS-BAY, one forecasting cycle costs approximately \$5.12 with GPT-5 and \$1.10 with DeepSeek-R1. Under 100 concurrent API requests, city-wide inference latency is 73.8 s for GPT-5 and 158.6 s for \mbox{DeepSeek-R1}, both within a five-minute refresh interval.

\section{Related Work}
\label{sec:related_work}
Deep spatio-temporal models achieve strong accuracy with abundant local data~\citep{li2018diffusion,yu2018spatio,wu2019graph}, yet target-city data scarcity motivates cross-city transfer. Existing approaches align source regions via meta-learning and domain adaptation~\citep{wang2019cross,yao2019learning,jin2022selective}, transfer graph structures or pattern banks~\citep{lu2022spatiotemporal,jin2023transgtr,liu2023crosscity}, or leverage generative and large-scale pretraining~\citep{yuan2024unist,yuan2024spatiotemporal,crossdiff2026}. However, these existing methods compress source experience into global parameters or coarse prototypes, introducing noise when matched histories diverge across urban contexts (Appendix~\ref{app:related_work}).

Recent studies adapt LLMs to time series via serialization, reprogramming, or urban instruction tuning~\citep{gruver2023large,jin2024timellm,li2024urbangpt,Bigcity}. Retrieval-augmented models instead incorporate external historical time series into forecasting~\citep{han2025raft,ning2025tsrag,jiang2025stratats}, yet rely on static prompts without learning from errors. Meanwhile, verbal reflection frameworks refine LLM outputs via iterative self-feedback~\citep{madaan2023selfrefine,shinn2023reflexion,flairr}, but lack trace-grounded attribution and bounded conditional updates under scarce target feedback. R$^2$-Transfer fills this gap with aligned retrieval, explicit reasoning traces, and verified conditional reflection.

\section{Conclusion}
\label{sec:conclusion}
In this paper, we propose R$^2$-Transfer, an evidence-grounded verbal reflection framework for cross-city few-shot forecasting. R$^2$-Transfer integrates spatio-temporal retrieval, analogical forecasting with explicit reasoning traces, and trace-grounded reflection with conditional verbal memories and bounded verification before testing. Experiments across three cross-city benchmarks show that \mbox{R$^2$-Transfer} outperforms state-of-the-art baselines on 15 of 18 few-shot evaluations, especially at medium and long horizons. Further evaluations confirm the value of reasoning traces, verbal guidance, targeted reflection, and backbone portability. Our work shows the potential of evidence-grounded reflection for reliable forecasting under scarce target data.
\clearpage
\section*{Limitations}
R$^2$-Transfer introduces higher inference latency and monetary cost than lightweight graph networks, and forecasting accuracy varies across LLM backbones. Compact open-weight backbones can reduce inference cost at a moderate trade-off in long-horizon accuracy. Retrieval effectiveness also depends on the coverage and quality of source-city observations and spatial metadata. Noisy metadata, missing POIs, or large cross-city discrepancies in sensing infrastructure and mobility dynamics can weaken retrieved analogies. Moreover, R$^2$-Transfer freezes the knowledge base, verbal memories, and prompts before testing. The framework therefore requires a new adaptation phase to address abrupt post-deployment distribution shifts. Our current evaluation covers three city pairs across traffic speed and bike demand, with POI semantics examined only on the bike-demand benchmark. Future work will extend cross-city alignment and lower-cost inference to broader urban domains under severe domain shifts.



\bibliography{custom}

\appendix
\noindent\textbf{Appendix Organization.} Appendix~\ref{app:exp_details} details the datasets, baselines, evaluation metrics, data processing, and implementation settings. Appendix~\ref{app:additional_analysis} presents the full 13-baseline comparison, knowledge-base visualizations, a case study, a full reasoning trace example, zero-shot transfer evaluations, statistical significance tests, POI semantic granularity results, and hyperparameter sensitivity analyses. Appendix~\ref{app:related_work} reviews related work on cross-city spatio-temporal forecasting and LLM-based forecasting.

\section{Experimental Details}
\label{app:exp_details}
\subsection{Datasets}
\label{app:datasets}
We use two traffic dataset pairs without POIs and one bike-demand dataset pair with POIs. METR-LA is the source dataset and PEMS-BAY is the target dataset in the first traffic setting; Didi-Shenzhen is the source dataset and Didi-Chengdu is the target dataset in the second. NY Bike is the source dataset and DC Bike is the target dataset. For the bike-demand setting with POIs, Tables~\ref{tab:traffic_stats} and~\ref{tab:dataset_details} summarize the statistics of the traffic and bike-demand datasets, respectively.

METR-LA and PEMS-BAY use 5-minute intervals, Didi-Chengdu and Didi-Shenzhen use 10-minute intervals, and NY Bike and DC Bike use 1-hour intervals. We process every source dataset chronologically. Entries constructed from the first 90\% of the source timeline enter the initial knowledge base directly, while the remaining 10\% serves as warm-up adaptation data with reflection enabled. For each target city, only the first three training days are available for few-shot adaptation, and the disjoint final 10\% forms the test set. All adaptation queries and test queries use a stride of 24 to construct non-overlapping 24-step windows comprising a 12-step history and a 12-step future.

\begin{table}[tb]
\centering
\vspace{-2mm}
\caption{Statistics of the traffic datasets used in the experiments.}
\label{tab:traffic_stats}
\resizebox{\columnwidth}{!}{
\begin{tabular}{lcccc}
\hline
Datasets & METR-LA & PEMS-BAY & Didi-Chengdu & Didi-Shenzhen \\
\hline
\# Nodes   & 207   & 325   & 524   & 627   \\
\# Edges   & 1,722 & 2,694 & 1,120 & 4,845 \\
Interval   & 5 min & 5 min & 10 min & 10 min \\
Time span  & 34,272 & 52,116 & 17,280 & 17,280 \\
Mean       & 58.274 & 61.776 & 29.023 & 31.001 \\
Std        & 13.128 & 9.285 & 9.662 & 10.969 \\
\hline
\end{tabular}
}
\vspace{-2mm}
\end{table}

\begin{table}[tb]
\centering
\vspace{-2mm}
\caption{Statistics of the bike-demand datasets. Longitude and latitude indicate the spatial ranges of the selected datasets.}
\label{tab:dataset_details}
\resizebox{\columnwidth}{!}{
\begin{tabular}{lcccc}
\hline
City Abbr. & Longitude $W_c$ & Latitude $H_c$ & Time & \# Bikes \\
\hline
New York (NY) &
$[74.059,\,73.863]$ &
$[40.645,\,40.848]$ &
1/1--31/12, 2016 &
13.8M \\

Washington (DC) &
$[77.127,\,76.926]$ &
$[38.798,\,38.969]$ &
1/1--31/12, 2016 &
2.7M \\
\hline
\end{tabular}
}
\vspace{-2mm}
\end{table}

\subsection{Baselines and Evaluation Metrics}
\label{app:baselines}
We compare R$^2$-Transfer with the following baselines:

$\bullet$ \textbf{HA} is a classical statistical baseline that predicts future traffic conditions using the historical average (HA) of observations at the same or similar time periods.

$\bullet$ \textbf{ARIMA~\cite{williams2003modeling}} models temporal dependencies using autoregression, differencing, and moving-average components.

$\bullet$ \textbf{DCRNN~\cite{li2018diffusion}} models traffic dynamics as a diffusion process on a directed graph and integrates diffusion convolution with recurrent neural networks.

$\bullet$ \textbf{GWN~\cite{wu2019graph}} combines graph convolution with dilated causal convolutions for spatio-temporal forecasting.

$\bullet$ \textbf{DSTAGNN~\cite{lan22a}} is a dynamic spatio-temporal aware graph neural network for traffic flow forecasting.

$\bullet$ \textbf{FOGS~\cite{xuanfogs}} introduces first-order gradient supervision and a learning-based graph construction module for traffic flow forecasting.

$\bullet$ \textbf{TransGTR~\cite{jin2023transgtr}} is a transferable graph structure learning framework for cross-city traffic forecasting.

$\bullet$ \textbf{TPB~\cite{liu2023crosscity}} performs cross-city few-shot traffic forecasting by constructing a traffic pattern bank from data-rich source cities.

$\bullet$ \textbf{GPD~\cite{yuan2024spatiotemporal}} is a generative pre-training framework for spatio-temporal few-shot learning under urban data scarcity.

$\bullet$ \textbf{UniST~\cite{yuan2024unist}} is a prompt-empowered universal spatio-temporal foundation model pretrained across diverse urban forecasting tasks.

$\bullet$ \textbf{BIGCity~\cite{Bigcity}} is a universal spatio-temporal foundation model unifying trajectory and traffic-state representation learning for cross-city generalization.

$\bullet$ \textbf{UrbanGPT~\cite{li2024urbangpt}} is a spatio-temporal foundation model integrating spatio-temporal encoders with instruction-tuned LLMs for zero-shot and few-shot urban forecasting.

$\bullet$ \textbf{XRAG4TS~\cite{jiang2025stratats}} is a retrieval-augmented LLM framework that selectively transfers relevant temporal patterns from data-rich source cities for cross-city forecasting.

We use MAE and RMSE to measure the discrepancy between the multi-step predictions and ground truth. These metrics are defined as
\begin{equation}
\operatorname{MAE}(y,\hat{y}) =
\frac{1}{N}\sum_{i=1}^{N}\left|\hat{y}_i-y_i\right|,
\end{equation}
and
\begin{equation}
\operatorname{RMSE}(y,\hat{y}) =
\sqrt{\frac{1}{N}\sum_{i=1}^{N}(\hat{y}_i-y_i)^2},
\end{equation}
where $y_i$ is the ground-truth value, $\hat{y}_i$ is the corresponding prediction, and $N$ is the total number of predicted samples.

\subsection{Data Processing and Implementation Details}
\label{app:impl}
\begin{figure*}[tb]
    \vspace{-2mm}
    \centering
    \includegraphics[width=0.9\linewidth,pagebox=cropbox]{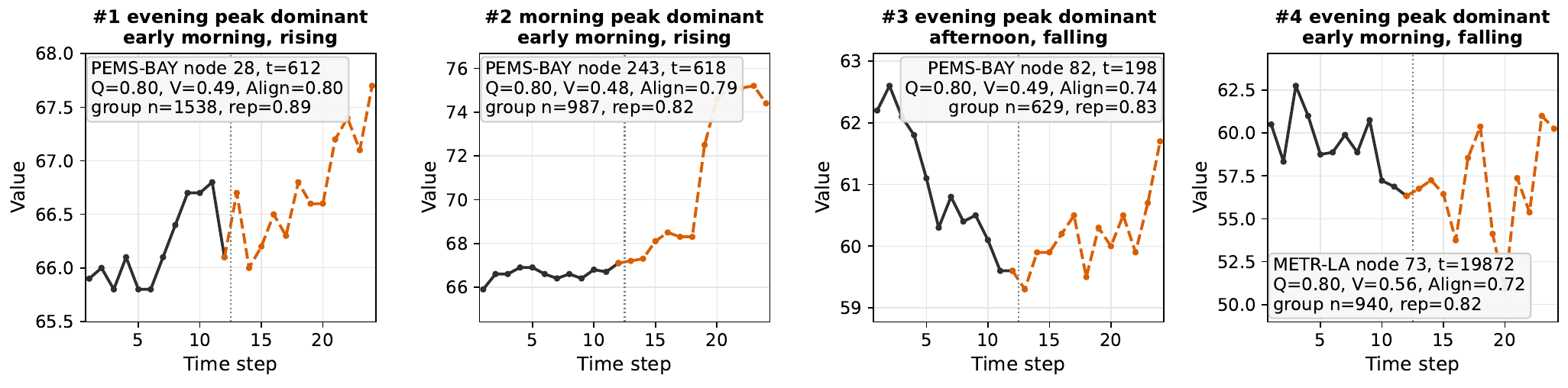}
    \vspace{-2mm}
    \caption{Representative entries of the four largest knowledge-base groups under the M-P setting.}
    \vspace{-1.5mm}
    \label{fig:kb_vis}
\end{figure*}
\begin{figure*}[tb]
    \vspace{-2mm}
    \centering
    \includegraphics[width=0.9\textwidth,pagebox=cropbox]{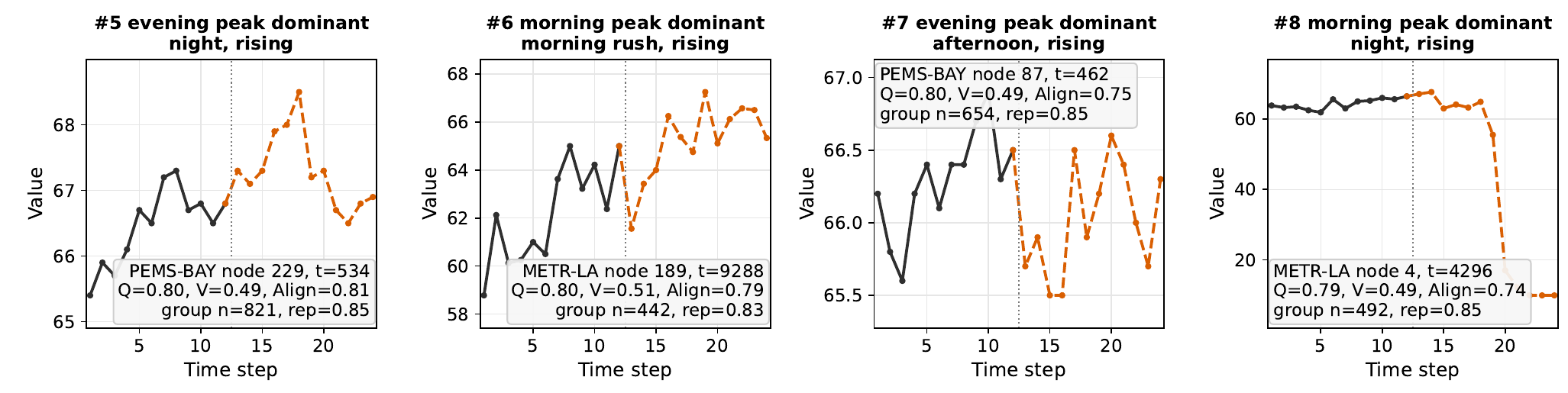}
    \vspace{-2mm}
    \caption{Representative entries of knowledge-base groups 5--8 under the M-P setting.}
    \vspace{-3mm}
    \label{fig:kb_vis_appendix}
\end{figure*}
\noindent\textbf{Entry Encoding and Cross-City Spatial Alignment.}
For each non-overlapping window, a pretrained Temporal Convolutional Network (TCN) extracts the continuous temporal embedding $z_i^{\mathrm{tp}}$, and a pretrained Graph WaveNet encoder over a corridor-level hypergraph extracts the unaligned spatial embedding $\tilde{z}_i^{\mathrm{sp}}$. Seasonal-Trend decomposition using Loess (STL) extracts the textual temporal semantics $c_i^{\mathrm{tp}}$ and an entry quality score measuring seasonal and trend strength from each history window $x_i$. When POIs are available, a textual template summarizes nearby POIs before the LLM rewrites source-city descriptions into the unified vocabulary $c_i^{\mathrm{sp}}$.

Because source and target cities exhibit mismatched spatial embedding distributions, R$^2$-Transfer maps each source spatial embedding into the target space through a linear residual transformation
\begin{equation}
    z_i^{\mathrm{sp}} = (I + W)\tilde{z}_i^{\mathrm{sp}} + \beta,
    \label{eq:alignment}
\end{equation}
where $I$ is the identity matrix, $W \in \mathbb{R}^{d \times d}$ is a learnable projection matrix for embedding dimension $d = 64$, and $\beta \in \mathbb{R}^d$ is a bias vector. We train this mapping with a multi-kernel Maximum Mean Discrepancy (MMD) loss against target-city adaptation spatial embeddings using Gaussian kernels with bandwidths ranging from $\sigma_0 / 4$ to $4\sigma_0$, where $\sigma_0$ denotes the mean squared pairwise distance of pooled source and target embeddings in each batch. We optimize the mapping with Adam for 20 epochs using a learning rate of 0.001, a batch size of 64, gradient clipping at 5.0, zero weight decay, and zero dropout. Both encoders and the spatial alignment mapping train exclusively on source data and target adaptation data.

\noindent\textbf{Bounded Knowledge Base Maintenance.}
To maintain broad pattern coverage within a compact store, R$^2$-Transfer bounds $\mathcal{B}$ at capacity $|\mathcal{B}|_{\max} = 50{,}000$. New entries enter $\mathcal{B}$ directly until the store reaches capacity. Thereafter, admission balances STL-derived entry quality against temporal-embedding similarity to existing entries. The framework applies a default redundancy threshold of 0.98 and relaxes this threshold to 0.95 for query patterns recorded in $\mathcal{M}_{\mathrm{KB}}$ as lacking reliable references. A high-quality candidate replaces its most similar stored entry when matching a recorded gap in $\mathcal{M}_{\mathrm{KB}}$, and otherwise the framework discards redundant candidates.

\noindent\textbf{Retrieval, Reflection, and Evaluation Settings.}
We set the coarse candidate-set size $N_{\mathrm{ret}}$ to 3 and the reflection relative-margin parameter $\gamma$ to 0.15. Discrete perspective weights in $\mathcal{M}_{\mathrm{RT}}$ initialize at the medium level and shift by one discrete level per revision. All baselines receive identical source and target data budgets with zero access to test labels. By default, R$^2$-Transfer uses GPT-o1 without parameter fine-tuning. During adaptation, R$^2$-Transfer processes queries chronologically, computes each forecasting error only after all 12 future steps become observable within the adaptation span, and freezes $\mathcal{B}$, $\mathcal{M}_{\mathrm{KB}}$, $\mathcal{M}_{\mathrm{RT}}$, $\mathcal{M}_{\mathrm{P}}$, and $\pi_{\mathrm{P}}$ before testing. All main results report the mean and standard deviation over five runs.

\section{Additional Experimental Analysis}
\label{app:additional_analysis}
\subsection{Full Baseline Comparison}
\label{app:full_comparison}
Table~\ref{tab:overall_full} reports the complete few-shot comparison across all 13 baselines on M-P, S-C, and N-D, complementing Table~\ref{tab:overall_comparison} with two classical statistical baselines (HA and ARIMA) and four single-city spatio-temporal graph baselines (DCRNN, GWN, DSTAGNN, and FOGS). Classical statistical models degrade rapidly over medium and long horizons, while single-city graph networks underperform cross-city transfer and LLM-based methods under three-day target scarcity because their parameters cannot generalize directly from source-city topologies.

\begin{table*}[tb]
\vspace{-2mm}
\centering
\footnotesize
\setlength{\tabcolsep}{1.2pt}
\newcommand{\result}[2]{\shortstack{#1\\[-1pt]{\scriptsize $\pm$#2}}}
\caption{Performance comparison on METR-LA $\rightarrow$ PEMS-BAY (M-P), Didi-Shenzhen $\rightarrow$ Didi-Chengdu (S-C), and NY Bike $\rightarrow$ DC Bike (N-D). Each cell reports the mean above its standard deviation, with best means in \textbf{bold} and second-best \underline{underlined}. Improve reports the relative error reduction over the best competing method.}
\label{tab:overall_full}
\vspace{-3mm}
\resizebox{\textwidth}{!}{%
\begin{tabular}{l *{18}{c}}
\toprule
\multirow{3}{*}{\textbf{Method}}
& \multicolumn{6}{c}{\textbf{M-P}}
& \multicolumn{6}{c}{\textbf{S-C}}
& \multicolumn{6}{c}{\textbf{N-D}} \\
\cmidrule(lr){2-7} \cmidrule(lr){8-13} \cmidrule(lr){14-19}
& \multicolumn{2}{c}{\textbf{5 min}}
& \multicolumn{2}{c}{\textbf{15 min}}
& \multicolumn{2}{c}{\textbf{60 min}}
& \multicolumn{2}{c}{\textbf{10 min}}
& \multicolumn{2}{c}{\textbf{30 min}}
& \multicolumn{2}{c}{\textbf{120 min}}
& \multicolumn{2}{c}{\textbf{1 hour}}
& \multicolumn{2}{c}{\textbf{3 hours}}
& \multicolumn{2}{c}{\textbf{12 hours}} \\
\cmidrule(lr){2-3} \cmidrule(lr){4-5} \cmidrule(lr){6-7}
\cmidrule(lr){8-9} \cmidrule(lr){10-11} \cmidrule(lr){12-13}
\cmidrule(lr){14-15} \cmidrule(lr){16-17} \cmidrule(lr){18-19}
& MAE & RMSE & MAE & RMSE & MAE & RMSE
& MAE & RMSE & MAE & RMSE & MAE & RMSE
& MAE & RMSE & MAE & RMSE & MAE & RMSE \\
\midrule
HA
& \result{2.98}{0.66} & \result{6.89}{1.49} & \result{2.92}{0.40} & \result{6.78}{1.56} & \result{5.23}{0.46} & \result{9.80}{2.23}
& \result{2.85}{0.32} & \result{3.99}{0.71} & \result{3.28}{0.56} & \result{4.69}{0.78} & \result{5.33}{0.39} & \result{7.06}{0.54}
& \result{2.24}{0.36} & \result{4.49}{0.87} & \result{2.59}{0.55} & \result{4.30}{1.13} & \result{2.77}{0.72} & \result{4.79}{0.94} \\
ARIMA
& \result{2.08}{0.11} & \result{4.30}{0.38} & \result{2.41}{0.16} & \result{5.12}{0.60} & \result{5.00}{0.26} & \result{9.43}{1.21}
& \result{2.81}{0.29} & \result{3.86}{0.68} & \result{3.25}{0.27} & \result{4.52}{0.42} & \result{5.23}{0.69} & \result{6.80}{0.86}
& \result{2.04}{0.45} & \result{3.28}{0.84} & \result{2.46}{0.54} & \result{3.89}{0.60} & \result{2.57}{1.04} & \result{4.86}{0.91} \\
\midrule
DCRNN
& \result{1.43}{0.07} & \result{2.34}{0.08} & \result{1.89}{0.12} & \result{3.87}{0.10} & \result{3.40}{0.13} & \result{6.08}{0.17}
& \result{2.29}{0.05} & \result{3.30}{0.08} & \result{2.87}{0.04} & \result{4.11}{0.08} & \result{4.16}{0.15} & \result{5.75}{0.19}
& \result{1.27}{0.08} & \result{2.67}{0.10} & \result{1.74}{0.05} & \result{3.54}{0.60} & \result{2.21}{0.09} & \result{4.20}{0.06} \\
GWN
& \result{1.44}{0.08} & \result{2.39}{0.12} & \result{1.94}{0.10} & \result{3.88}{0.11} & \result{3.20}{0.06} & \result{6.13}{0.09}
& \result{2.44}{0.06} & \result{3.32}{0.10} & \result{2.95}{0.12} & \result{4.21}{0.16} & \result{4.22}{0.12} & \result{5.80}{0.14}
& \result{1.23}{0.08} & \result{2.62}{0.11} & \result{1.72}{0.10} & \result{3.54}{0.16} & \result{2.12}{0.12} & \result{4.47}{0.09} \\
DSTAGNN
& \result{1.33}{0.11} & \result{2.21}{0.17} & \result{1.85}{0.21} & \result{3.35}{0.16} & \result{3.35}{0.24} & \result{6.25}{0.20}
& \result{2.45}{0.13} & \result{3.46}{0.16} & \result{2.94}{0.17} & \result{4.11}{0.20} & \result{4.37}{0.23} & \result{5.98}{0.27}
& \result{1.49}{0.10} & \result{2.75}{0.12} & \result{1.81}{0.12} & \result{3.58}{0.11} & \result{2.30}{0.16} & \result{4.59}{0.12} \\
FOGS
& \result{1.24}{0.09} & \result{2.22}{0.07} & \result{1.82}{0.08} & \result{3.30}{0.13} & \result{3.22}{0.12} & \result{6.19}{0.15}
& \result{2.30}{0.09} & \result{3.29}{0.11} & \result{2.86}{0.08} & \result{4.13}{0.11} & \result{4.17}{0.12} & \result{5.81}{0.13}
& \result{1.35}{0.07} & \result{2.71}{0.06} & \result{1.79}{0.08} & \result{3.23}{0.08} & \result{2.06}{0.10} & \result{4.12}{0.07} \\
\midrule
TransGTR
& \result{1.12}{0.03} & \result{2.14}{0.08} & \result{1.78}{0.10} & \result{3.38}{0.14} & \result{3.26}{0.17} & \result{5.64}{0.30}
& \result{2.26}{0.10} & \result{3.21}{0.36} & \result{2.72}{0.15} & \result{4.17}{0.21} & \result{3.73}{0.23} & \result{5.65}{0.31}
& \result{1.18}{0.17} & \result{2.47}{0.09} & \result{1.65}{0.10} & \result{\textbf{2.93}}{0.13} & \result{1.98}{0.11} & \result{3.64}{0.08} \\
TPB
& \result{1.09}{0.06} & \result{1.91}{0.09} & \result{1.60}{0.14} & \result{3.16}{0.15} & \result{3.28}{0.22} & \result{5.47}{0.19}
& \result{2.13}{0.09} & \result{3.08}{0.11} & \result{2.67}{0.08} & \result{3.84}{0.10} & \result{3.49}{0.10} & \result{5.04}{0.08}
& \result{1.23}{0.07} & \result{2.45}{0.06} & \result{1.60}{0.07} & \result{3.11}{0.09} & \result{2.00}{0.12} & \result{3.82}{0.10} \\
GPD
& \result{\underline{1.07}}{0.05} & \result{1.96}{0.04} & \result{1.56}{0.08} & \result{3.23}{0.10} & \result{3.12}{0.12} & \result{5.39}{0.23}
& \result{2.18}{0.05} & \result{3.12}{0.03} & \result{2.54}{0.04} & \result{3.76}{0.07} & \result{3.51}{0.08} & \result{\underline{4.77}}{0.15}
& \result{\underline{1.13}}{0.04} & \result{2.40}{0.05} & \result{\underline{1.53}}{0.05} & \result{3.00}{0.09} & \result{1.98}{0.14} & \result{4.06}{0.11} \\
UniST
& \result{1.98}{0.04} & \result{3.49}{0.09} & \result{2.22}{0.07} & \result{4.74}{0.13} & \result{4.07}{0.14} & \result{7.56}{0.21}
& \result{2.30}{0.10} & \result{3.17}{0.09} & \result{2.72}{0.13} & \result{4.00}{0.17} & \result{4.06}{0.15} & \result{5.69}{0.19}
& \result{1.35}{0.07} & \result{2.83}{0.10} & \result{1.92}{0.11} & \result{3.86}{0.13} & \result{2.27}{0.14} & \result{4.52}{0.11} \\
BIGCity
& \result{1.56}{0.05} & \result{2.58}{0.06} & \result{1.97}{0.09} & \result{3.47}{0.17} & \result{3.39}{0.22} & \result{5.73}{0.26}
& \result{2.20}{0.07} & \result{3.08}{0.07} & \result{2.68}{0.08} & \result{3.93}{0.08} & \result{3.77}{0.10} & \result{5.26}{0.15}
& \result{1.38}{0.05} & \result{2.96}{0.05} & \result{1.85}{0.08} & \result{3.70}{0.12} & \result{2.18}{0.1} & \result{4.65}{0.12} \\
UrbanGPT
& \result{1.10}{0.03} & \result{\underline{1.88}}{0.09} & \result{1.52}{0.07} & \result{\underline{3.01}}{0.14} & \result{2.99}{0.18} & \result{5.29}{0.20}
& \result{2.18}{0.11} & \result{3.32}{0.11} & \result{2.51}{0.13} & \result{3.69}{0.10} & \result{3.36}{0.15} & \result{4.88}{0.20}
& \result{1.14}{0.04} & \result{2.35}{0.08} & \result{1.65}{0.08} & \result{3.20}{0.10} & \result{1.93}{0.13} & \result{3.81}{0.14} \\
XRAG4TS
& \result{\textbf{1.03}}{0.07} & \result{\underline{1.88}}{0.06} & \result{\underline{1.49}}{0.09} & \result{3.02}{0.15} & \result{\underline{2.92}}{0.14} & \result{\underline{5.00}}{0.21}
& \result{\textbf{1.90}}{0.05} & \result{\underline{3.01}}{0.05} & \result{\underline{2.43}}{0.08} & \result{\underline{3.67}}{0.09} & \result{\underline{3.25}}{0.15} & \result{4.90}{0.23}
& \result{1.14}{0.07} & \result{\underline{2.33}}{0.14} & \result{\underline{1.53}}{0.10} & \result{3.04}{0.14} & \result{\underline{1.90}}{0.15} & \result{\underline{3.62}}{0.18} \\
\midrule
\textbf{R$^2$-Transfer}
& \result{\underline{1.07}}{0.06} & \result{\textbf{1.82}}{0.10} & \result{\textbf{1.34}}{0.10} & \result{\textbf{2.53}}{0.13} & \result{\textbf{2.41}}{0.18} & \result{\textbf{4.15}}{0.27}
& \result{\underline{2.06}}{0.11} & \result{\textbf{2.96}}{0.09} & \result{\textbf{2.39}}{0.15} & \result{\textbf{3.42}}{0.11} & \result{\textbf{2.94}}{0.21} & \result{\textbf{4.28}}{0.26}
& \result{\textbf{1.10}}{0.05} & \result{\textbf{2.26}}{0.07} & \result{\textbf{1.52}}{0.06} & \result{\underline{2.97}}{0.11} & \result{\textbf{1.81}}{0.14} & \result{\textbf{3.53}}{0.18} \\
\midrule
\rowcolor{gray!15}
\textbf{Improve}
& -- & +3.19\% & +10.07\% & +15.95\% & +17.47\% & +17.00\%
& -- & +1.66\% & +1.65\% & +6.81\% & +9.54\% & +10.27\%
& +2.65\% & +3.00\% & +0.65\% & -- & +4.74\% & +2.49\% \\
\bottomrule
\end{tabular}
}
\vspace{-3mm}
\end{table*}
\subsection{Knowledge Base Analysis}
\label{app:kb_analysis}
Fig.~\ref{fig:kb_vis} and Fig.~\ref{fig:kb_vis_appendix} together show the eight most populous entry groups under the M-P setting, grouped by temporal-embedding similarity. Each panel plots the representative entry of one group and reports five statistics: $Q$ is the entry quality score derived from STL decomposition, $V$ is the composite value score, Align is the confidence after cross-city spatial alignment, $n$ is the group size, and Rep is the representativeness of the plotted entry.

The visualization provides three observations. First, the groups retain distinct temporal regimes instead of collapsing source experience into a global summary. Their consistently high quality and representativeness confirm that the admission policy maintains a compact, nonredundant knowledge base. Second, temporal semantics distinguish entries with similar histories but different futures. Groups \#1 and \#2, for example, have nearly flat early-morning histories but different semantic labels and future trajectories: the morning-peak-dominant group surges as the peak approaches, whereas the evening-peak-dominant group rises only mildly. Third, aligned source entries are comparable with native target entries. Groups \#4, \#6, and \#8 originate from METR-LA but have alignment confidences in the same range as PEMS-BAY groups. In particular, group \#8 supplies a sharp congestion-onset pattern that is difficult to obtain from only three days of target data.

\subsection{Case Study}
\label{app:case_study}
\begin{figure}[tb]
    \centering
    \begin{subfigure}[b]{0.48\columnwidth}
        \centering
        \includegraphics[width=\linewidth]{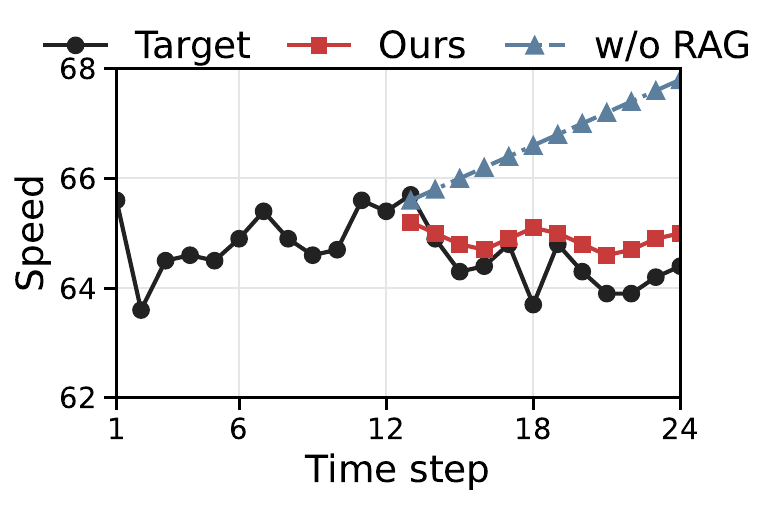}
        \caption{Comparison of the target future with predictions from R$^2$-Transfer and w/o RAG.}
        \label{fig:sub_a2}
    \end{subfigure}
    \hfill
    \begin{subfigure}[b]{0.48\columnwidth}
        \centering
        \includegraphics[width=\linewidth]{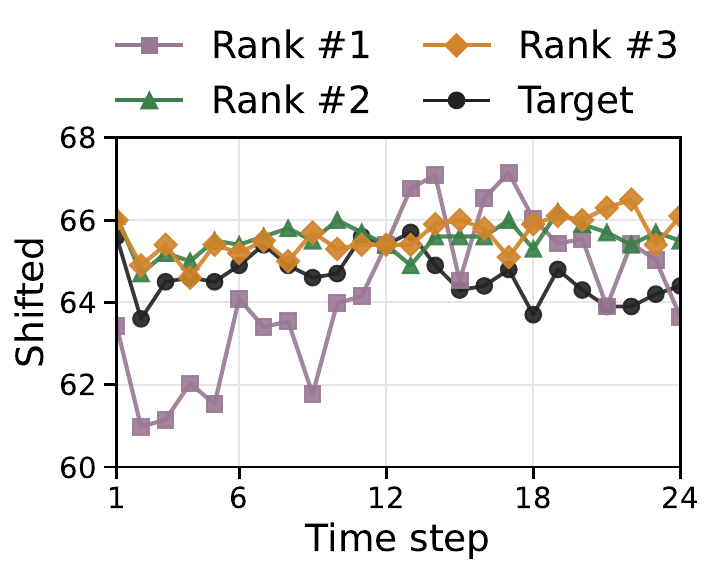}
        \caption{Top retrieved entries shifted to match the last target-history value.}
        \label{fig:sub_b2}
    \end{subfigure}
    \vspace{-2mm}
    \caption{Case study on M-P.}
    \vspace{-7mm}
    \label{fig:total2}
\end{figure}
Fig.~\ref{fig:total2} examines node 259 in PEMS-BAY under the M-P setting. In Fig.~\ref{fig:sub_b2}, coarse retrieval returns three candidates whose shifted future trajectories diverge in stability, as Rank \#1 oscillates sharply between 63.6 and 67.1 whereas Rank \#2 and Rank \#3 stay relatively stable around 65 to 66.5. This divergence shows why temporal similarity alone cannot determine a reliable cross-city analogy. Multi-perspective reranking therefore evaluates candidates using temporal semantics and aligned spatial embeddings, and the perspective weights in $\mathcal{M}_{\mathrm{RT}}$ select the final reference $b_{\mathrm{aug}}$.

Conditioned on $b_{\mathrm{aug}}$, analogical forecasting reconciles the target history with the retrieved future trajectory. In Fig.~\ref{fig:sub_a2}, the target history drifts mildly upward into the 64.5 to 65.6 range before the ground truth dips slightly and fluctuates around 63.7 to 64.8. Without retrieved cross-city knowledge, \textbf{w/o RAG} extrapolates that subtle upward drift into a persistent linear rise toward 67.8 and accumulates large long-horizon errors. Guided by the selected reference, R$^2$-Transfer discounts the local upward drift and forecasts a mild decline followed by stabilization around 64.6 to 65.2, avoiding the strong upward bias of the ablation and lowering 12-step MAE from 2.48 to 1.38. This case illustrates how explicit query-conditioned transfer keeps retrieval selection and analogical forecasting individually inspectable.

\subsection{Explainability}
\label{app:explainability}
R$^2$-Transfer generates a structured reasoning trace alongside every forecast, exposing how retrieved evidence supports numerical outputs and supplying verifiable grounds for reflection. To support self-assessment of retrieval reliability, the forecasting prompt also includes lightweight contextual metadata from the two unselected perspective nominees, covering their temporal context, spatial category, and nominating perspective without their raw series.

The representative M-P trace below walks through three auditable checks. First, retrieval quality assessment contrasts a poor temporal match caused by a five-hour offset against a reliable spatial match sharing the same evening-peak-dominant hub role, while noting low temporal diversity across candidate nominees. Second, the inference chain weighs the subtle upward drift in the target history against the stable retrieved trajectory and discounts the local slope as short-term noise. Third, error-pattern checking explicitly rules out Patterns 1 through 8 in $\mathcal{M}_{\mathrm{P}}$ because none matches the Sunday 00:00 early-morning weekend context, preventing unnecessary compensation. These explicit judgments give reflection a concrete evidence trail for failure diagnosis during adaptation.

\definecolor{kddblue}{RGB}{16,33,166}
\newtcolorbox{promptbox}[1]{
    enhanced,
    breakable,
    colback=white,
    colframe=kddblue,
    colbacktitle=kddblue,
    coltitle=white,
    fonttitle=\bfseries,
    title={#1},
    sharp corners,
    boxrule=0.8pt,
    left=1.5mm,
    right=1.5mm,
    top=1mm,
    bottom=1mm,
    before skip=4pt,
    after skip=4pt
}
\begin{promptbox}{LLM Reasoning Output}
\footnotesize
\textbf{Reasoning}

\textbf{Retrieval Quality Assessment}

\textbf{Temporal Match:}
Poor. No exact temporal match. Target is Sunday 00:00 (early morning weekend). Retrieved case is at 05:00 Sunday.

\textbf{Spatial Match:}
None.

\textbf{Spatial Alignment Reliability:}
Reliable. Spatial semantics can be used as validation.

\medskip
\textbf{RAG Quality Assessment}

\textbf{Diversity:}
Low. All cases are evening\_peak\_dominant hubs. Temporal diversity is limited; no case matches the target's early morning weekend slot.

\textbf{Concern:}
The lack of a temporally matched case at 00:00 weekend is the main weakness. Case 2 (Sunday 05:00) is the closest temporal match but still 5 hours off.

\medskip
\textbf{Inference Chain}

\textbf{Baseline Analysis:}
Target is Sunday 00:00 at an evening\_peak\_dominant node. Seasonal baseline for early morning weekend in such nodes is typically a stable, slightly declining or flat pattern as traffic is at its lowest point of the day. The historical sequence shows speeds around 64--65.6, with a very slight upward drift in the last few steps. The baseline expectation is for speeds to remain in the 64--66 range with minimal variation, possibly a very slight decline as the pre-dawn trough approaches.

\textbf{Trend Adjustment:}
The local trend is rising direction, linear shape, but the rise is extremely subtle. Given the early morning hour and weekend context, this slight rise is likely noise or a temporary fluctuation, not a sustained upward trend. The temporal match shows a very stable pattern with a slight rise followed by a slight decline, with future speeds also stable around 67. This supports a stable-to-slightly-declining expectation. No pre-peak dip pattern is relevant here as it is not afternoon. The rising trend should be discounted as insignificant.

\textbf{Spatial Check:}
Spatial alignment is reliable. The retrieved case is spatially similar (hub, evening\_peak\_dominant). The spatial semantics validate that early morning weekend at an evening\_peak\_dominant hub should be a quiet, stable period.

\textbf{Error Compensation:}
No error patterns are triggered. The target is at 00:00 Sunday (early morning weekend), not at 02:00--03:00 weekday (Pattern 1,2), not at midday weekend (Pattern 3), not at morning rush (Pattern 4,5), not at weekend afternoon with subtle rise (Pattern 6), not at 05:00 weekday (Pattern 7), and not at weekday midday (Pattern 8). The current reasoning strategy about pre-peak dip is not applicable as this is not afternoon. The stable pattern with minimal noise suggests no compensation is needed.

\textbf{Confidence Rationale:}
The target's historical sequence is very stable with low noise, and the early morning weekend period is typically predictable. The temporal match confirms a stable pattern. Spatial alignment is reliable. No error patterns are triggered. The main uncertainty is the exact speed level, but the pattern (stable, slight decline) is clear. Prediction will center around 65 with minor fluctuations.

\medskip
\textbf{Prediction}

\texttt{[65.2, 65.0, 64.8, 64.7, 64.9, 65.1, 65.0, 64.8, 64.6, 64.7, 64.9, 65.0]}
\end{promptbox}

\subsection{Zero-Shot Transfer Evaluation}
\label{app:zeroshot}
To evaluate cross-city generalization without target-city historical data, we compare $R^2$-Transfer with three state-of-the-art zero-shot spatio-temporal foundation models, UniST, BIGCity, and UrbanGPT, on M-P and N-D. We select these baselines as leading pretrained approaches designed for cross-city zero-shot forecasting. Under this setting, all target-city training observations are excluded, so the knowledge base and warm-up reflection rely solely on source-city entries while target-city adaptation is disabled. As shown in Table~\ref{tab:zeroshot}, $R^2$-Transfer achieves the best results on 11 of 12 zero-shot evaluations. On M-P, $R^2$-Transfer outperforms UrbanGPT across all horizons and reduces 60-minute MAE and RMSE by 11.14\% and 9.72\%. On N-D, $R^2$-Transfer reduces 3-hour MAE and RMSE by 11.28\% and 14.40\% and lowers 12-hour MAE and RMSE by 5.07\% and 8.55\% relative to UrbanGPT. Pretrained foundation models compress cross-city experience into global parameters, while $R^2$-Transfer retrieves query-relevant local entries from the source city. The retrieved reference futures supply explicit multi-step trajectories for medium- and long-horizon prediction. At the 1-hour horizon on N-D, UrbanGPT reaches an MAE of 1.26 versus 1.30 for $R^2$-Transfer, while $R^2$-Transfer lowers RMSE from 2.74 to 2.62. Without target-city entries, minor scale differences between cities slightly increase short-horizon MAE. However, retrieved local trajectories still suppress large prediction errors and improve RMSE.

\begin{table}[t]
\centering
\caption{Zero-shot transfer comparison against state-of-the-art pretrained spatio-temporal foundation models on M-P and N-D. Each cell reports MAE/RMSE. The best results are highlighted in \textbf{bold}.}
\label{tab:zeroshot}
\resizebox{\columnwidth}{!}{%
\begin{tabular}{l ccc ccc}
\toprule
\multirow{2}{*}{\textbf{Method}} & \multicolumn{3}{c}{\textbf{M-P}} & \multicolumn{3}{c}{\textbf{N-D}} \\
\cmidrule(lr){2-4} \cmidrule(lr){5-7}
& 5 min & 15 min & 60 min & 1 hour & 3 hours & 12 hours \\
\midrule
UniST & 2.31/4.76 & 2.43/4.97 & 4.24/7.66 & 1.49/2.96 & 2.09/3.77 & 2.43/5.05 \\
BIGCity & 1.64/2.70 & 2.11/4.17 & 3.86/6.35 & 1.45/3.13 & 2.18/4.01 & 2.55/5.36 \\
UrbanGPT & 1.28/2.23 & 1.79/3.36 & 3.50/5.97 & \textbf{1.26}/2.74 & 1.95/3.68 & 2.17/4.21 \\
\midrule
\rowcolor{gray!15}
\textbf{R$^2$-Transfer} & \textbf{1.17}/\textbf{1.91} & \textbf{1.61}/\textbf{3.08} & \textbf{3.11}/\textbf{5.39} & 1.30/\textbf{2.62} & \textbf{1.73}/\textbf{3.15} & \textbf{2.06}/\textbf{3.85} \\
\bottomrule
\end{tabular}%
}
\end{table}

\subsection{Statistical Significance Analysis}
\label{app:significance}
To verify whether the accuracy gains of $R^2$-Transfer exceed run-to-run variance, we conduct two-sided paired $t$-tests with Holm correction over five paired runs on M-P against XRAG4TS. We select XRAG4TS because XRAG4TS is the strongest competing baseline on M-P in Table~\ref{tab:overall_comparison}. We define each paired difference as the error of XRAG4TS minus that of $R^2$-Transfer, so positive values favor $R^2$-Transfer. Table~\ref{tab:significance} reports the mean differences, pointwise 95\% confidence intervals (CIs), $t$-statistics, and Holm-adjusted $p$-values across all six evaluations. The results confirm that the improvements of $R^2$-Transfer at medium and long horizons are statistically significant for both MAE and RMSE. At the 15-minute horizon, $R^2$-Transfer reduces MAE by 0.150 and RMSE by 0.490, with adjusted $p$-values of $2.36 \times 10^{-5}$ and $7.53 \times 10^{-6}$. At the 60-minute horizon, the mean reductions grow to 0.510 in MAE and 0.848 in RMSE, with adjusted $p$-values of $3.05 \times 10^{-5}$ and $2.69 \times 10^{-5}$. Over medium and long horizons, aligned local entries from the source city supply explicit multi-step reference futures that constrain long-term evolution, while adaptation reflection mitigates recurring reasoning biases. 

\begin{table}[t]
\centering
\caption{Two-sided paired $t$-tests between XRAG4TS and $R^2$-Transfer over five paired runs on M-P. Positive mean differences (XRAG4TS minus $R^2$-Transfer) favor $R^2$-Transfer. Statistically significant $p$-values after Holm correction ($p < 0.05$) are highlighted in \textbf{bold}.}
\label{tab:significance}
\resizebox{\columnwidth}{!}{%
\begin{tabular}{llcccc}
\toprule
\textbf{Horizon} & \textbf{Metric} & \textbf{Mean Diff.} & \textbf{95\% CI} & \textbf{$t(4)$} & \textbf{Holm-adj. $p$} \\
\midrule
\multirow{2}{*}{5 min} & MAE & $-0.042$ & $[-0.0786, -0.0054]$ & $-3.18$ & $0.0668$ \\
& RMSE & $+0.060$ & $[0.0018, 0.1182]$ & $2.86$ & $0.0668$ \\
\midrule
\multirow{2}{*}{15 min} & MAE & $+0.150$ & $[0.1376, 0.1624]$ & $33.54$ & $\mathbf{2.36 \times 10^{-5}}$ \\
& RMSE & $+0.490$ & $[0.4609, 0.5191]$ & $46.72$ & $\mathbf{7.53 \times 10^{-6}}$ \\
\midrule
\multirow{2}{*}{60 min} & MAE & $+0.510$ & $[0.4588, 0.5612]$ & $27.66$ & $\mathbf{3.05 \times 10^{-5}}$ \\
& RMSE & $+0.848$ & $[0.7713, 0.9247]$ & $30.68$ & $\mathbf{2.69 \times 10^{-5}}$ \\
\bottomrule
\end{tabular}%
}
\end{table}

\subsection{POI Semantic Granularity Analysis}
\label{app:poi}
To examine how the granularity of spatial semantics affects cross-city transfer, we evaluate three POI taxonomy levels on N-D. Specifically, L3 retains all 14 original POI categories, L2 groups them into six functional categories, and L1 aggregates them into four macro-categories. As shown in Table~\ref{tab:poi_granularity}, L3 achieves the best results on five of six evaluations and outperforms L2 across every horizon. Fine-grained categories preserve distinct mobility patterns across urban functions. This granularity helps spatio-temporal retrieval select source-city local entries with matching spatial contexts and improves analogical forecasting. In contrast, L2 degrades accuracy across all horizons relative to both L3 and L1, raising 3-hour MAE and RMSE to 1.99 and 3.56. This intermediate grouping merges POI types with divergent demand dynamics and splits types with similar rhythms. Such misalignment introduces noise into spatial-semantic retrieval. 

\begin{table}[t]
\centering
\caption{Effect of POI semantic granularity on N-D. Each cell reports MAE/RMSE, and the best results are highlighted in \textbf{bold}. The shaded row denotes the default configuration used in R$^2$-Transfer.}
\label{tab:poi_granularity}
\resizebox{\columnwidth}{!}{%
\begin{tabular}{l c ccc}
\toprule
\textbf{POI Level} & \textbf{\# Categories} & \textbf{1 hour} & \textbf{3 hours} & \textbf{12 hours} \\
\midrule
L1 (Macro) & 4 & \textbf{1.09}/2.35 & 1.55/3.30 & 2.00/3.77 \\
L2 (Functional) & 6 & 1.30/2.65 & 1.99/3.56 & 2.07/3.78 \\
\midrule
\rowcolor{gray!15}
\textbf{L3 (Original)} & 14 & 1.10/\textbf{2.26} & \textbf{1.52}/\textbf{2.97} & \textbf{1.81}/\textbf{3.53} \\
\bottomrule
\end{tabular}%
}
\end{table}

\subsection{Hyperparameter Sensitivity Analysis}
\label{app:hyperparam}
\begin{figure}[tb]
\centering
\includegraphics[width=\linewidth]{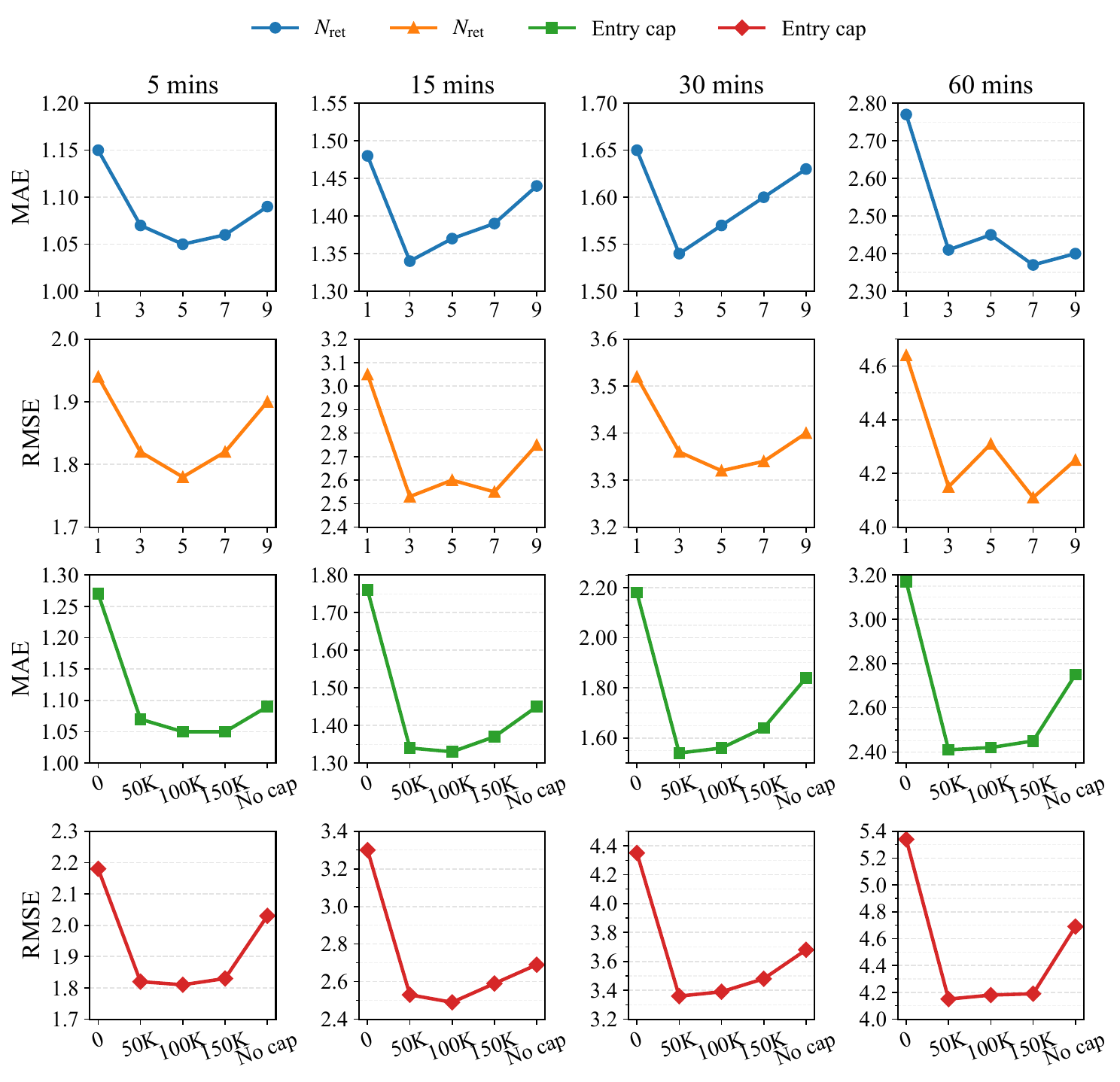}
\caption{Hyperparameter sensitivity across time steps on M-P. The first two rows vary the number of coarse retrieved entries $N_{\mathrm{ret}}$, and the last two rows vary the knowledge base capacity.}
\label{fig:hyperparameter_4x4}
\vspace{-3mm}
\end{figure}

We further conduct hyperparameter analysis for the capacity of knowledge base and the number of coarse retrieved entries $N_{\mathrm{ret}}$ on M-P. As shown in Fig.~\ref{fig:hyperparameter_4x4}, increasing the coarse candidate-set size $N_{\mathrm{ret}}$ from 1 to 3 improves both MAE and RMSE at every prediction horizon. A candidate set containing only one entry provides limited coverage for multi-perspective reranking. An overly large candidate set introduces weakly matched or entries with low matching accuracy or redundancy. Although $N_{\mathrm{ret}}=5$ and $N_{\mathrm{ret}}=7$ achieve isolated improvements, $N_{\mathrm{ret}}=3$ provides stable accuracy with lower retrieval cost.

For the knowledge base capacity, increasing $|\mathcal{B}|_{\max}$ from 0 to 50K entries improves performance. Performance saturates beyond 50K entries. A capacity of 100K entries provides marginal gains for several short-term metrics but increases the errors at the 30 and 60 minute horizons. Removing the capacity constraint further degrades performance. An undersized knowledge base cannot cover sufficient local patterns, whereas an unbounded knowledge base retains more redundant or low-quality entries and weakens retrieval reliability. The same trend holds on N-D, where $N_{\mathrm{ret}}=3$ and $|\mathcal{B}|_{\max}=50\text{K}$ achieve 1.81 MAE and 3.53 RMSE at the 12-hour horizon with no consistent gains from larger settings.

\section{Related Work}
\label{app:related_work}
\subsection{Cross-City Spatio-Temporal Forecasting}
Deep spatio-temporal forecasting models capture temporal and spatial dependencies through recurrent networks, graph convolutions, adaptive graphs, and dynamic graph learning~\cite{li2018diffusion,yu2018spatio,wu2019graph,shang2021discrete,lan22a,xuanfogs}. However, their strong performance usually relies on sufficient target-city observations. Cross-city forecasting alleviates this requirement by transferring knowledge from data-rich cities.
Existing methods mainly follow four directions. First, region alignment, meta-learning, and domain adaptation transfer representations or reduce distribution gaps across cities, as in RegionTrans, MetaST, STAN, DASTNet, and CrossTReS~\cite{wang2019cross,yao2019learning,pan2019urban,fang2022when,tang2022dastnet,jin2022selective}. Second, few-shot methods reconstruct target graphs, learn transferable meta-knowledge, or generate prediction networks~\cite{lu2022spatiotemporal,yuan2024spatiotemporal,LYU2025131483}. Third, TransGTR transfers graph structures, while TPB and MTPB summarize recurrent traffic patterns into single- or multi-scale pattern banks~\cite{jin2023transgtr,liu2023crosscity,liu2025mtpb}. Fourth, pFedCTP, STBaT, UniST, FlashST, and OpenCity improve generalization through federated learning, balanced or large-scale pre-training, and prompt tuning~\cite{zhang2024pfedctp,hao2025stbat,yuan2024unist,li2024flashst,li2025opencity}.
Nevertheless, most methods transfer source-city knowledge through global, dataset-level, or region-level carriers, such as model parameters, latent representations, graph structures, and pattern prototypes. Although region weighting and pattern banks reduce irrelevant transfer, the knowledge supporting a specific forecasting task is local and context-dependent. Transferring source patterns without matching both temporal dynamics and spatial context introduces noise and degrades accuracy.
\subsection{LLMs for Spatio-Temporal Forecasting}
\label{app:llm_related_work}
LLM-based time-series forecasting methods can be broadly divided into three groups. The first group represents numerical sequences in a form that language models can process directly. LLMTime serializes numerical values into strings and performs forecasting through next-token prediction~\cite{gruver2023large}. The second group adapts pretrained language models to temporal data. GPT4TS applies pretrained language models to general time-series analysis~\cite{zhou2023one}. Time-LLM reprograms temporal inputs into representations compatible with a frozen language model~\cite{jin2024timellm}. TEST aligns time-series embeddings with textual prototypes~\cite{sun2024test}. LLM4TS adapts pretrained language models to data-efficient forecasting~\cite{chang2023llm4ts}. S$^2$IP-LLM learns prompts from the semantic space of a language model~\cite{pan2024s2ip}. aLLM4TS adapts language models through multi-patch prediction~\cite{bian2024allm4ts}. LangTime combines language-guided temporal representations with reinforcement learning-based fine-tuning~\cite{niu2025langtime}. The third group incorporates spatial information or urban knowledge into language-based forecasting. UrbanGPT integrates spatio-temporal representations with instruction tuning~\cite{li2024urbangpt}. UrbanLLM applies LLM reasoning to urban activity planning and management~\cite{jiang2024urbanllm}. FSTLLM uses the contextual knowledge of LLMs for few-shot spatio-temporal forecasting~\cite{jiang2025fstllm}. ST-LINK introduces spatially enhanced attention and memory retrieval for traffic forecasting~\cite{jeon2025stlink}. Time-VLM combines temporal, textual, and visual information through a pretrained vision-language model~\cite{zhong2025timevlm}.

Retrieval-augmented forecasting introduces external historical knowledge into the prediction process. RAG first establishes a general framework for combining retrieval and generation~\cite{lewis2020retrieval}. TimeRAG retrieves similar historical sequences to support LLM-based forecasting~\cite{yang2024timerag}. Retrieval-augmented diffusion models use related time series as references during denoising~\cite{liu2024ratd}. TimeRAF learns a retriever for selecting information from a time-series knowledge base~\cite{zhang2024timeraf}. TS-RAG retrieves historical sequences for zero-shot forecasting~\cite{ning2025tsrag}. RAFT directly combines the histories and futures of retrieved training samples with the current input~\cite{han2025raft}. Recent retrieval-augmented time-series models further study retrieval for time-series foundation models~\cite{tire2026retrieval}. XRAG4TS extends retrieval-augmented forecasting to cross-city time-series prediction~\cite{jiang2025stratats}. Reflection frameworks further enable LLMs to improve reasoning without parameter fine-tuning through iterative self-feedback, prompt refinement, and evolving reflection memories~\cite{madaan2023selfrefine,shinn2023reflexion,flairr,lu2026pgbench}.
\end{document}